%% file: main.tex
\documentclass{article}

\usepackage[main, final]{neurips_2026}

\usepackage[utf8]{inputenc} 
\usepackage[T1]{fontenc}    
\usepackage{url}            
\usepackage{booktabs}       
\usepackage{amsfonts}       
\usepackage{nicefrac}       
\usepackage{microtype}      
\usepackage{xcolor}         

\usepackage{mymath}
\usepackage{braket}
\usepackage{algorithm}
\usepackage{algpseudocode}
\usepackage{placeins}

\usepackage{thmtools}
\usepackage{thm-restate}

\usepackage{nameref}
\definecolor{ForestGreen}{rgb}{0.1333,0.5451,0.1333}
\definecolor{DarkRed}{rgb}{0.8,0,0}
\definecolor{Red}{rgb}{0.9,0,0}
\definecolor{RoyalBlue}{rgb}{0.25, 0.41, 0.88} 

\usepackage[colorlinks=true,
    linkcolor=Red,
    anchorcolor=RoyalBlue,
    citecolor=ForestGreen,
    linktocpage=true,
    pagebackref=true]{hyperref}

\usepackage{tcolorbox}
\tcbuselibrary{skins,breakable}
\tcbset{enhanced jigsaw}

\usepackage{mdframed}

\newenvironment{fminipage}%
  {\begin{Sbox}\begin{minipage}}%
  {\end{minipage}\end{Sbox}\fbox{\TheSbox}}

\usepackage{enumitem}

\definecolor{DarkRed}{rgb}{0.5,0.1,0.1}
\definecolor{RUscarlet}{rgb}{0.95,0.1,0.1}
\definecolor{DarkBlue}{rgb}{0.1,0.1,0.5}

\input{math-macros}

\usepackage[noabbrev,nameinlink]{cleveref}

\crefname{property}{property}{Property}
\creflabelformat{property}{(#1)#2#3}
\crefname{equation}{eq}{Eq}
\creflabelformat{equation}{(#1)#2#3}

\newtheorem{mdresult}{Result}
\newenvironment{result}{\begin{mdframed}[backgroundcolor=lightgray!40,topline=false,rightline=false,leftline=false,bottomline=false,innertopmargin=5pt,innerbottommargin=5pt]\begin{mdresult}}{\end{mdresult}\end{mdframed}}

\title{Quantum Best Arm Identification with Limited \\ 
Round of Adaptivity: Lower Bounds and Algorithms}

\author{
 Haoran Li \\
 School of Artificial Intelligence\\
 Shenzhen University\\
 \texttt{lihr@szu.edu.cn}\\
 \And 
 Chen Wang \\
 Department of Computer Science\\
 Rensselaer Polytechnic Institute\\
 \texttt{wangc33@rpi.edu}
 \And 
 Xuchuang Wang \thanks{Work was done when the author was at University of Massachusetts Amherst.} \\
 Department of Computer Science\\
 Hong Kong Baptist University\\
 \texttt{xuchuangw@hkbu.edu.hk}
}

\begin{document}

\maketitle

\begin{abstract}
    Best arm identification, also known as pure exploration, is a fundamental problem in the multi-armed bandit (MAB) model.
    The problem has received attention from the quantum computing perspective, and recent quantum algorithms have achieved $O(n/\Delta_{[2]})$ query complexity for identifying the best arm with high constant probability.
    Here, and throughout, we use $\Delta_{[2]}$ to denote the mean reward gap between the best and second-best arms.
    Despite the quadratic speed-up in query complexity, all of these algorithms require $\Omega(\log(1/\Delta_{[2]}))$ or $\Omega(\log n)$ adaptive rounds that switch between quantum and classical computation.
    Motivated by the practical cost of adaptivity on 
    quantum hardware, where each round incurs substantial resource overhead, 
    we study quantum best arm identification with no or very limited adaptivity.
    On the lower bound side, we prove that any non-adaptive quantum algorithm must make $\Omega(n\log n)$ queries when $\Delta_{[2]}=O(1)$, establishing a separation between adaptive and non-adaptive algorithms.
    To complement this lower bound, we present an algorithm that identifies the best arm with high constant probability using $O(n/\Delta_{[2]})$ queries and only $\ceil{\logstar(n)}+1$ adaptive rounds.
    En route to the lower bound, we show that the instances and techniques used to prove adaptivity lower bounds for classical bandits, such as those of Agarwal et al.\ [COLT'17], do not extend to the quantum setting.
    As such, we adopt the polynomial method to prove our adaptivity lower bounds. To the best of our knowledge, this represents the first application of the polynomial method in this context, which may be of independent interest.
\end{abstract}

\input{sections/intro.tex}

\input{sections/relatedwork.tex}

\input{sections/prelim}
\input{sections/alg-fixed-background}
\input{sections/lower-bound}
\input{sections/main-algorithm}
\input{sections/conclusion}

\section*{Acknowledgment}
The authors would like to thank the anonymous NeurIPS reviewers for their helpful reviews and discussions.
Part of the theoretical results was obtained via extensive interaction with Google Gemini Ultra.
The authors manually wrote most of the paper, including the technical proofs, and will take full responsibility for the results.

\bibliographystyle{plainnat}
\bibliography{ref}

\newpage
\appendix

\input{appendix/alg-fixed-background}
\input{appendix/lower-bound}
\input{appendix/main-algorithm}

\newpage
\input{checklist}

\end{document}

%% file: math-macros.tex
\newcommand{\Bracket}[1]{\Big[#1\Big]}
\newcommand{\paren}[1]{\ensuremath{\left(#1\right)}\xspace}
\newcommand{\card}[1]{\left\vert{#1}\right\vert}

\newcommand{\ceil}[1]{{\left\lceil{#1}\right\rceil}}

\newcommand{\logstar}{\ensuremath{\log^{*}}\xspace}

\DeclareMathOperator*{\Prob}{\ensuremath{\textnormal{Pr}}}
\renewcommand{\Pr}{\Prob}

\newcommand{\tower}{\ensuremath{\uparrow\uparrow}\xspace}

\newenvironment{tbox}{\begin{tcolorbox}[
		enlarge top by=5pt,
		enlarge bottom by=5pt,
		 breakable,
		 boxsep=2pt,
                  left=5pt,
                  right=7pt,
                  top=10pt,
                  arc=0pt,
                  boxrule=1pt,toprule=1pt,
                  colback=white
                  ]
	}
{\end{tcolorbox}}

\newcommand{\II}{\ensuremath{\mathbb{I}}}

\newcommand{\mireal}[1][]{
  \ifx\relax#1\relax%
    \II(\mione \,; \mitwo)%
  \else%
    \II(\mione \,; \mitwo\mid #1)%
  \fi
}

\newcommand{\arm}{\ensuremath{\textnormal{arm}}\xspace}

\newcommand{\ptilde}{\ensuremath{\widetilde{p}}\xspace}

\newcommand{\bern}[1]{\ensuremath{\textnormal{Bern}(#1)}\xspace}

\renewcommand{\leq}{\leqslant}
\renewcommand{\le}{\leq}
\renewcommand{\geq}{\geqslant}
\renewcommand{\ge}{\geq} 

\newcommand{\myqed}[1]{\let\qed\relax \hspace*{\fill} #1 \ensuremath{\square}}

\newcommand{\rket}[1]{\ensuremath{|#1\rangle}\xspace}

\newcommand{\calA}{\ensuremath{\mathcal{A}}\xspace}
\newcommand{\calO}{\ensuremath{\mathcal{O}}\xspace}
\newcommand{\calU}{\ensuremath{\mathcal{U}}\xspace}
\newcommand{\calI}{\ensuremath{\mathcal{I}}\xspace}

\newcommand{\Igood}{\ensuremath{\calI_{\textnormal{good}}}\xspace}

\newcommand{\Ptilde}{\ensuremath{\widetilde{P}}\xspace}

%% file: sections/intro.tex
\section{Introduction}
\label{sec:intro}

The multi-armed bandit (MAB) problem is a fundamental framework for sequential decision-making under uncertainty, capturing the central tension between \emph{exploration} (gathering information about uncertain options) and \emph{exploitation} (leveraging current knowledge to make good decisions)~\citep{lattimore2020bandit}. Since its introduction by~\citet{robbins1952some}, the MAB model has become a cornerstone of online learning, with far-reaching applications in clinical trials \citep{villar2015multi}, recommendation systems \citep{li2010contextual}, online advertising \citep{chapelle2011empirical}, hyperparameter tuning \citep{li2018hyperband}, communication networks \citep{anandkumar2011distributed}, and adaptive experimental design \citep{burtini2015survey}. 
Within this model, the \emph{best arm identification} (BAI) problem~\citep{Even-DarMM06,audibert2010best,jamieson2014best} has emerged as a canonical pure-exploration formulation, 
in which the learner aims to identify the arm with the highest mean reward using as few samples as possible. 
BAI cleanly captures the statistical complexity of identifying the best option for a broad range of applications, from A/B testing to model and hyperparameter selection. 

The recent rise of quantum computing has motivated the study of \emph{quantum best arm identification} (QBAI)~\citep{casale2020quantum,wang2021quantum,wan2023quantum,wang2025quantum}, where the learner is granted quantum oracle access to the reward distributions of the arms. 
By exploiting amplitude estimation and amplification, quantum algorithms can achieve a quadratic speedup over classical multi-armed bandits in sample complexity. 
For instance, the recent work of \cite{wan2023quantum,wang2025quantum} used \emph{weak quantum oracle}, which resembles arms with means $p$, and achieves $O(n/\Delta_{[2]}\log(1/\delta))$ query complexity for identifying the best arm with probability at least $1-\delta$.
Here, and throughout, we use $\Delta_{[2]}$ to denote the mean reward gap between the best and second-best arms.
This opens the door to dramatically more efficient pure-exploration procedures, and it makes QBAI a natural benchmark for understanding the power of quantum data access in sequential learning.

A caveat in the above algorithms is that they are \emph{fully adaptive}. 
In other words, in these algorithms, the learner can update its sampling strategy after every single observation.
However, in many real-world applications, decisions cannot be revised after every individual outcome.
In the classical setting, notable examples include clinical trials, where the outcomes are only available after long follow-up periods, andmlarge-scale scientific experiments, which are usually organized into discrete experimental campaigns~\citep{PerchetRCS15,Agarwal0AK17,GaoHRZ19,JinSXC19,JinT0HXG21,Jin00X024}. 
These constraints have driven a rich line of work on bandits with \emph{limited rounds of adaptivity} (also known as \emph{batched bandits}), where the learner is restricted to only a small number $r$ of adaptive decisions, and only non-adaptive batches of queries are allowed in each round. 
The goal is to characterize the trade-off between the number of rounds $r$ and the resulting sample complexity, and ideally to match the fully-adaptive bound using non-adaptive algorithms. 
In the quantum setting, the case for limiting adaptivity is even more compelling.
Each adaptive round requires measuring the quantum state, processing the outcome classically, and preparing new circuits. 
Even with future fault-tolerant quantum devices, measurement and classical feedback remain substantially slower than coherent gate operations~\citep{VenkateswaranO21,BaoLYYZ26}.
Moreover, queries within a non-adaptive round can be distributed across multiple quantum processors, whereas adaptive rounds are inherently sequential.
As a result, an algorithm whose quantum speedup relies on a large number of adaptive rounds may see much of its advantage eroded once these costs are accounted for. 
Therefore, we ask the following question, motivated by both theoretical curiosity and practical quantum advantages:
\begin{quote}
\centering
    \emph{Can we design quantum BAI algorithms with no or limited adaptivity and the optimal query complexity?}
\end{quote}

\noindent
\textbf{Round of adaptivity in existing work.}
We focus on the quantum MAB with the weak quantum oracle setting (\cite{wan2023quantum,wang2025quantum}), where the access is given in the form of $\Ocal_i:\ket{0}\mapsto\sqrt{p_i}\ket{1}+\sqrt{1-p_i}\ket{0}$, and the amplitude $p_i$ resembles the mean reward of the arm.
In this model, the algorithm of \cite{wang2025quantum} achieves $O(n/\Delta_{[2]} \log{1/\delta})$ queries\footnote{The algorithm can actually be adjusted to an instance-sensitive query complexity of $O(\sum_{i=2}^{n}\frac{1}{\Delta_{[i]}}\log(\frac{n}{\delta}))$ query complexity, where $\Delta_{[i]}$ is the gap between the best and the $i$-th best arms. Nevertheless, we focus only on the worst-case optimal query complexity in this work.} for $1-\delta$ sample complexity, and although not explicitly mentioned, their algorithm can converge in $\log(1/\Delta_{[2]})$ rounds.
A core component of their algorithm is to simulate the gap elimination procedure (see, e.g.~\cite{KarninKS13}) in the quantum setting.
In the regime where we know the value of $\Delta_{[2]}$ a priori, we can instead simulate the median elimination procedure (see, e.g.~\cite{Even-DarMM06}) to obtain $O(\log{n})$ rounds of adaptivity. 
In classical computation, \cite{Agarwal0AK17} proved that $\Theta(\log^*(n))$ rounds are necessary and sufficient to obtain the worst-case \emph{sample complexity} of $O(n/\Delta^2_{[2]})$ for high constant success probability. 
Since quantum computation is much more powerful in various aspects, we would naturally wonder whether quantum BAI algorithms can achieve much better round efficiency, and even get non-adaptive algorithms with the optimal query complexity.

\noindent
\textbf{Our contributions.} In this paper, we give the first set of positive and negative results for quantum best arm identification under limited rounds of adaptivity.
Our first contribution is to rule out quantum advantage for non-adaptive algorithms: we prove a strong lower bound for non-adaptive algorithms that, when $\Delta_{[2]}$ is a constant, any one-round algorithm has to use $\Omega(n\log{n})$ queries to find the best arm with probability at least $1/2+\Omega(1)$.

\begin{result}[Informal of \Cref{thm:quantum-lower-bound}]
\label{rst:lb-informal}
Any quantum algorithm that finds the best arm among $n$ arms with probability at least $1/2+\Omega(1)$ when $\Delta_{[2]}=O(1)$ has to use $\Omega(n\log{n})$ queries.
\end{result}

When $\Delta_{[2]}$ is a constant, the algorithm with $O(\log{(1/\Delta_{[2]})})$ rounds can achieve $O(n)$ query complexity (for high constant success probability).
Therefore, our lower bound essentially shows that, despite using the quantum model, \emph{some level} of adaptivity is still required to obtain the optimal query complexity.

On the technical side, a first glance, \Cref{rst:lb-informal} might look natural and not very surprising: after all, in the classical setting, such a lower bound is known (\cite{Agarwal0AK17}).
However, we show in \Cref{sec:classical-adversarial-inadequacy-main} that quantum algorithms can make the hard instance in the classical setting not hard at all. 

\begin{result}[Informal of \Cref{lem:alg-against-hard-dist-fixed-p,lem:alg-against-hard-dist-unknown-p}]
\label{rst:classical-instance-not-work}
There exists an algorithm that given the hard instance family for single-round algorithms in the classical setting, finds the best arm with success probability at least $1-\delta$ using $O(\frac{n}{\Delta_{[2]}}\log(\frac{1}{\delta}))$ queries and a single round.
\end{result}

\Cref{rst:classical-instance-not-work} implies that to obtain a lower bound in the form of \Cref{rst:lb-informal}, we must work with substantially different hard instance families, and we will need to use new techniques. 
We give a more detailed discussion in our technical overview section below.

Finally, since getting the optimal $O(n/\Delta_{[2]})$ query is impossible for non-adaptive algorithms, we naturally ask whether it is possible to obtain the same query complexity with \emph{limited} rounds of adaptivity.
We answer the above question in the affirmative in the following result.
\begin{result}[Informal of \Cref{thm:main-upper-bound}]
\label{rst:log-star-n-round-algorithm}
There exists an algorithm that given any $n$-arm quantum multi-armed bandit instance, finds the best arm with success probability at least $1-\delta$ using $O(\frac{n}{\Delta_{[2]}}\log(\frac{1}{\delta}))$ queries and $\ceil{\log^*(n)}+1$ rounds.
\end{result}

For any realistic $n$, the number of rounds for this algorithm is at most $6$. 
In fact, \Cref{rst:log-star-n-round-algorithm} can be generalized to finding top-$k$ arms with  $O(\frac{n}{\Delta_{[2]}}\log(\frac{k}{\delta}))$ query complexity.

\noindent
\textbf{Notation in adaptive rounds.} We frequently use the $\tower$ and $\log^*$ notation when discussing the number of adaptive rounds.
As standard, $2 \tower r$ denotes a tower of $r$ twos, i.e., $2 \tower 1 = 2$ and $2 \tower r = 2^{2 \tower (r-1)}$, and, for instance, $2 \tower 4 = 2^{2^{2^{2}}} = 65536$.
Its inverse $\logstar(n)$ is the number of times $\log$ must be applied to $n$ before the result is at most $1$, so $\logstar(n) \leq 5$ for all $n \leq 2 \tower 5$, and $2 \tower 5$ is larger than the number of observable particles in the universe.

\noindent
\subsection{Technical Overview}
We start with our lower bound since it contains our main technical contribution. 
Classical lower bounds to prove bandits with limited rounds, such as the results in round-sample trade-off by \cite{Agarwal0AK17}, heavily relies on information-theoretic tools like the Kullback-Leibler (KL) divergence.
At a very high level, these lower bound use the single-round condition to establish conditional independence between the samples written into a transcript, and use the chain rule to bound the ``knowledge'' for any non-adaptive algorithm could gain.
However, as we will discuss, these tools no longer work in the quantum setting.

In the quantum bandit setting, we apply unitary transformations instead of drawing classical samples, which makes the information-theoretical tools inapplicable.
Furthermore, and perhaps more importantly, the canonical ``hard instances'' used in classical proofs no longer work. 
These instances are often specified in the following way: the optimal arm has a mean of $1/2+\Delta$ and all $n-1$ sub-optimal arms have the same $1/2$ mean.
However, as we will show in \Cref{sec:classical-adversarial-inadequacy-main}, these instance families are \emph{not hard} for quantum algorithms, and a quantum algorithm can easily find the best arm with $O(n)$ queries when $\Delta=O(1)$ in a non-adaptive manner.
Therefore, we will use fundamentally different tools to obtain $\Omega(n\log{n})$ lower bound in the quantum setting.

Our solution, which is also our core technical novelty, is the usage of the \emph{polynomial method} for suboptimal arms with \emph{varying means}.
Based on the seminal work of \cite{BealsBCMW01}, this method connects the query complexity of a quantum algorithm with the \emph{degree of polynomials} that represent the algorithm.
Because a single-round algorithm commits its queries non-adaptively to each arm in advance, its success probability on any given arm can be described by a bounded-degree polynomial with a deterministic degree.
Furthermore, we sample the means of the suboptimal arms uniformly at random from $[1/4,1/2]$. The consequence here is that the algorithm now has to maintain low success probability for almost the entire interval $[1/4,1/2]$.
On the other hand, the algorithm has to be correct when the the mean is $1/2+\Delta$, which means the polynomial that represents the algorithm has to ``jump'' in a small region. 
We then use Chebyshev polynomials to lower bound the degree required for such a jump, which leads to our main lower bound.

Our upper bound using $O(\log^*{(n)})$ rounds of adaptivity is inspired by the algorithm in \cite{Agarwal0AK17}.
In the classical setting, their algorithm proceeds by an \emph{aggressive elimination} procedure: in round $\ell$, the algorithm increase the number of samples by $2\tower \ell$ and only keep the top $2^\ell/(2\tower \ell)$ fraction of arms. 
We observe that the correctness of the high-probability comparisons does \emph{not} interfere with the quantum amplitude estimation; therefore, we adapt their analysis to get our algorithm.

%% file: sections/relatedwork.tex
\section{Related Work}

\textbf{Multi-armed bandits.}
Multi-armed bandits (MAB) constitute a fundamental problem in machine learning and sequential decision-making. 
While covering the vast literature of MAB is impossible in this work (we refer readers to \citet{lattimore2020bandit} as a great resource to read about bandits), a major line of research in recent years has been designing algorithms that operate under strict practical constraints. 
Notable examples include MABs under memory constraints in streaming models \citep{AssadiW20}, combinatorial constraints in the action spaces \citep{chen2013combinatorial}, and stringent differential privacy requirements \citep{Chowdhury023}. 
Our focus of adaptive rounds is among these constraints, and we will discuss later in this section.

\textbf{Quantum multi-armed bandits.}
The quantum version of MAB has attracted significant interests in recent years.
In particular, the key question is whether we can use quantum computing to achieve \emph{efficiency advantage} for online learning.
Existing literature has explored quantum algorithms for both regret minimization~\citep{wan2023quantum,WGAW23HeavyTailQMAB,SiamGL26} and best arm identification~\citep{casale2020quantum,wang2021quantum,wang2025quantum}. 
These works typically achieve quadratic speedups on the dependency of $\Delta_{[i]}$ (the sub-optimality gaps) by substituting classical sampling with quantum amplitude amplification and estimation (\cite{brassard2000quantum}).
On the other hand, most existing quantum MAB frameworks implicit assume \emph{full adaptivity}. 
As argued in, e.g., \citep{VenkateswaranO21,BaoLYYZ26}, in quantum architectures, the communication latency between classical and quantum processors, measurement overheads, and fragile coherence times make such highly adaptivity prohibitively expensive, which motivated our study of adaptivity.

\textbf{Round of adaptivity in bandits.} Round of adaptivity is an important notion in classical stochastic bandits, and a line of work has explored algorithms and lower bounds for both pure exploration and regret minimization \citep{PerchetRCS15,JunJNZ16,Agarwal0AK17,GaoHRZ19,JinSXC19,JinT0HXG21,Jin00X024}.
Early results in stochastic MAB often obtain round complexity of $\Theta(\log{n})$ using elimination-based techniques (see, e.g.~\cite{Even-DarMM06,KalyanakrishnanS10,ChenL15c}) or $\Theta(n)$ using UCB-based approaches (see, e.g.~\cite{AuerCF02,audibert2010best,GarivierC11,BubeckC12}, and references therein).

The problem is also known as ``batched bandits'' in the community.
For the pure exploration (best arm identification) problem, the results in \cite{Agarwal0AK17} is the closest to ours, which also studied the case when the $\Delta\leq \Delta_{[k]}$ value is known and obtained $\logstar(n)$ round with $O(\frac{n}{\Delta^2})$ samples.
However, our work is different from theirs in two main aspects: i) instead of using sampling in the stochastic bandits, our model uses \emph{quantum oracles} to represent the arms, and the quantum subroutines may interfere with the techniques in stochastic bandits; and ii) more importantly, the lower bound techniques for round-based algorithm entirely breaks down for the quantum setting (see \Cref{sec:round-lb-quantum-oracle-main} for more discussion).

\textbf{Round of adaptivity in broader learning problems.}
As mentioned by \cite{Agarwal0AK17}, one of the motivations for studying the limited round of adaptivity is due to applications in \emph{active learning}, where each round is treated as the process for the agent to query data items.
Apart from active learning, the notion of adaptive rounds is used used extensively in noisy comparisons (e.g.,~\citep{Busa-FeketeSCWH13,ChenS15,BravermanMW16,ShahW17,Agarwal0AK17}) and collaborative learning (e.g.,~\citep{HillelKKLS13,Tao0019,WHCW19Arxiv,Karpov0020,Karpov023}).
We remark that although these problems share similar ideas, it is usually \emph{not} possible to find direct reductions between the problems unless the techniques are quite versatile.

%% file: sections/prelim.tex
\section{Preliminaries}

\noindent
\textbf{Stochastic Multi-armed Bandits (MAB).}
In the stochastic case, an MAB instance consists of $n$ arms for some integer $n$, and each of the arms is associated with a reward distribution with an unknown mean $p_i$.
When querying an arm $i \in [n]$, one obtains a reward drawn from its reward distribution, i.e.,
\begin{align*}
    X_i \sim \bern{p_i},
\end{align*}
where $\bern{\cdot}$ represents the Bernoulli distribution.

\noindent
\textbf{Best arms identification.}
The objective of BAI is that, given an $n$-arm MAB instance and a confidence parameter $\delta \in (0,1)$, design an algorithm that 
finds the best arm, defined as the arm with the highest mean reward $p^* := \max_{i\in[n]} p_i$, with a probability of at least $1-\delta$ and a minimum number of samples.
In this problem, a commonly used parameter is the \emph{sub-optimality gap}: let $p_{[i]}$ be the $i$-th highest mean, we define
\begin{align*}
    \Delta_{[i]} := p^* - p_{[i]}.
\end{align*}
In particular, we frequently use $\Delta_{[2]}$ to denote the gap between the best and second best arms.

\noindent
\textbf{Weak quantum oracle.}
In the weak quantum oracle proposed by \citet{wan2023quantum} and used in \citet{wang2023quantum}, each arm $i$ is associated with an oracle $\Ocal_i$ defined as follows:
\begin{align*}
    \Ocal_i: \ket{0} \to \sqrt{p_i} \ket{1} + \sqrt{1-p_i} \ket{0}, \quad i \in [n].
\end{align*}
The algorithm can query the oracle $\Ocal_i$ for any arm $i$ and obtain a quantum state that encodes the reward distribution of arm $i$.
If one measures the state $\Ocal_i \ket{0}$ in the computational basis, one obtains a reward of $1$ with probability $p_i$ and a reward of $0$ with probability $1-p_i$, which is consistent with the stochastic MAB setting.
However, the quantum oracle allows for more general quantum operations, such as unitary operations and quantum amplitude amplification.

\begin{figure}[t]
    \centering
    \includegraphics[width=0.81\textwidth]{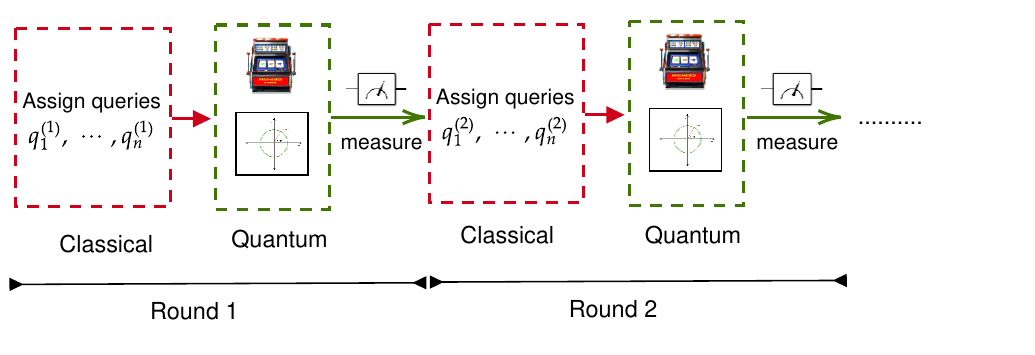}
    \caption{\label{fig:rounds-of-adaptivity} An illustration of the rounds of adaptivity. Here, $q^{(r)}_{i}$ represents the queries assigned to arm $i$ in round $r$.}
\end{figure}

\noindent
\textbf{Limited rounds of adaptivity.}
Intuitively, a \emph{round} in multi-armed bandits means that the operations we applied before we utilize any outcome from the algorithm. 
We provide a formal definition for adaptive rounds and $r$-round algorithms as follows.
\begin{definition}[Round of adaptivity]
    \label{def:round-of-adaptivity}
    For any quantum BAI algorithm, we define an \emph{adaptive round} of an algorithm as the operations between two consecutive measurements of the algorithm.
    More specifically, let $\Pi$ be a \emph{transcript} maintained by the algorithm,
    an adaptive round $r$ contains the following phases:
    \begin{enumerate}[leftmargin=0pt, itemindent=1.5em,parsep=0pt,partopsep=0pt,topsep=2pt, itemsep=1pt]
        \item \textbf{Classical query preparation step:} The algorithm computes the number of queries $(q^{(r)}_1,\cdots,q^{(r)}_n)$ assigned to each arm based on transcript $\Pi$ using classical computation.
        \item \textbf{Quantum queries and computation:} Based on the instructions computed in the query preparation step, the algorithm prepares a quantum circuit $U_t$ that encodes $q^{(r)}_i$ queries to each $\arm_i$. 
        \item \textbf{Measurement:} After the quantum operations of $U_t$, the algorithm performs a projective measurement and adds the outcomes to the transcript $\Pi$.
    \end{enumerate}
    We say a quantum MAB algorithm is an $r$-round algorithm if it outputs an arm using at most $r$ rounds of adaptivity.
    An illustration of the adaptive round notion we discussed in \Cref{def:round-of-adaptivity} can be found in \Cref{fig:rounds-of-adaptivity}.
\end{definition}

%% file: sections/alg-fixed-background.tex
\section{Pitfall of Classical Adversarial Instances for Quantum Lower Bounds}
\label{sec:classical-adversarial-inadequacy-main}
In this section, we prove that the adversarial instance distribution used in \cite{Agarwal0AK17} \emph{cannot} be used to establish $\omega(n)$ single-round query lower bounds when $\Delta_{[2]}=O(1)$ in the quantum setting. 
This highlights the necessity for using fundamentally different instance distributions and techniques to obtain meaningful single-round lower bounds.

By Yao's minimax principle, a common approach to study lower bounds in bandits is to use \emph{adversarial instance family (distributions)}.
In many bandit papers, especially those studied computational constraints (e.g., memory and rounds) on the bandits, the adversarial instance family is often obtained by a distribution in the following paradigm:
\begin{itemize}[leftmargin=0pt, itemindent=1.5em,parsep=0pt,partopsep=0pt,topsep=2pt, itemsep=1pt]
    \item $(n-1)$ arms with a known ``background mean'' $p$.
    \item one arm placed uniformly at random among the $n$ indices with mean $p+\Delta$.
\end{itemize}
Note that to use Yao's minimax principle, the values for $p$ and $\Delta$ must be known. 
In the quantum language, the instance distribution $\mathcal{D}_n^{\Delta, p}$ formulated by \cite{Agarwal0AK17} can be given as follows.

\begin{tbox}
    \textbf{Distribution $\mathcal{D}_n^{\Delta, p}$} (A hard input distribution on $n$ coins with gap parameter $\Delta$):
    \begin{itemize}
        \item Fix any arbitrary value $\Delta \in (0, 1/2)$ and a constant $p < 1-\Delta$.
        \item Sample an index $i^* \in [n]$ uniformly at random.
        \item Let the quantum amplitude of arm $i$ (oracle $\mathcal{O}_i$) be
        \begin{align*}
        \begin{cases}
         \mathcal{O}_i: \ket{0} \to \sqrt{p+\Delta} \ket{1} + \sqrt{1-p-\Delta} \ket{0}, \text{ if $i=i^*$}\\
        \mathcal{O}_i: \ket{0} \to \sqrt{p} \ket{1} + \sqrt{1-p} \ket{0}, \text{ otherwise}
        \end{cases}
        \end{align*}
    \end{itemize}
\end{tbox}
We will use $p_i$ to denote the amplitude of $\mathcal{O}_i$, and we assume $\Delta=O(1)$ to drop the dependency on $\Delta$ and simplify terms.
A natural idea here is to use the same instance distribution and see whether we can obtain $\Omega(n \log{n})$ lower bound on the query complexity to find the best arm with success probability of at least $1/2+\Omega(1)$.
However, perhaps surprisingly, such an attempt cannot work since we can actually design an \emph{algorithm} for the adversarial instance.

In what follows, we will first prove that for the exact distribution $\mathcal{D}_n^{\Delta, p}$, we can design a single-round algorithm that finds the best arm with probability at least $1-\delta$ and $O(n\log(1/\delta))$ queries (again, we treat $\Delta=O(1)$).
Then, we will show that, even if we change the ``background mean'' $p$ to an unknown value (using a distribution), we can still find an algorithm with the same guarantees.

We first formalize the statement we want to prove before getting to the algorithm.
\begin{restatable}{lemma}{AlgAgainstHardDistFixedP}
\label{lem:alg-against-hard-dist-fixed-p}
Given distribution $\mathcal{D}_n^{\Delta, p}$ with fixed parameter $\Delta=O(1)$ and $p$, there exists a single-round algorithm that given any instance sampled from $\mathcal{D}_n^{\Delta, p}$ , finds the arm with amplitude $p+\Delta$ with probability $1-\delta$ using $O(n\log(\frac{1}{\delta}))$ queries.
\end{restatable}

Since the parameter $p$ in $\mathcal{D}_n^{\Delta, p}$ is given a prior, we will naturally wonder whether we can the algorithmic approach by letting the background parameter $p$ to be \emph{unknown}. 
To keep the framework consistent with Yao's minimax principle, we
consider a modified instance distribution $\widetilde{\mathcal{D}}_n^{\Delta}$ where the ``background mean'' $p$ is drawn uniformly at random from $[\Delta, 1-\Delta]$. 
The distribution for $p$ is known, but the \emph{value} remains hidden from the algorithm.
The formal description of the distribution $\widetilde{\mathcal{D}}_n^{\Delta}$ is given as follows.

\begin{tbox}
    \textbf{Distribution $\widetilde{\mathcal{D}}_n^{\Delta}$} (A hard input distribution with an unknown background parameter):
    \begin{itemize}
        \item Fix any arbitrary constant $\Delta \in (0, 1/2)$.
        \item Sample $p \sim U[\Delta, 1-\Delta]$.
        \item Sample an index $i^* \in [n]$ uniformly at random.
        \item Let the quantum amplitude of $\arm_i$ (oracle $\calO_i$) be defined as prescribed by $\mathcal{D}_n^{\Delta, p}$.
    \end{itemize}
\end{tbox}

Because $p$ is unknown, we cannot compute the rotation matrix $R_y(-2\theta_p)$, and algorithm in \Cref{lem:alg-against-hard-dist-fixed-p} can no longer be used. 
However, we show that there is still a single-round quantum algorithm that solves this instance: this algorithm will utilize the powerful destructive SWAP test in quantum circuits.

\begin{restatable}{lemma}{AlgAgainstHardDistUnknownP}
\label{lem:alg-against-hard-dist-unknown-p}
Given distribution $\widetilde{\mathcal{D}}_n^{\Delta}$ with unknown parameter $p$ and fixed parameter $\Delta=O(1)$, there exists a single-round algorithm that finds the arm with amplitude $p+\Delta$ with probability at least $1-\delta$ using $O(n\log(1/\delta))$ queries.
\end{restatable}

\Cref{lem:alg-against-hard-dist-fixed-p,lem:alg-against-hard-dist-unknown-p} showed that we cannot hope to use the hard instances in classical bandits to prove round lower bounds for quantum MAB.

%% file: sections/lower-bound.tex
\section{One-round Lower Bound for Quantum MAB}
\label{sec:round-lb-quantum-oracle-main}
In this section, we show that despite the issues we encountered in \Cref{sec:classical-adversarial-inadequacy-main}, we can still prove single-round lower bounds for quantum MAB.
As we will see in the section, our hard instance distribution and techniques are all quite different from existing work like \cite{Agarwal0AK17}. 
We start with presenting our formal main theorem.

\begin{restatable}{theorem}{MainLowerBound}
\label{thm:quantum-lower-bound}
Any single-round quantum algorithm that finds the best arm with probability at least $1/2+\Omega(1)$ requires $Q = \Omega\paren{\min\left(n^{4/3}, \, \frac{n}{\Delta_{[2]}} + \frac{n \log n}{\sqrt{\Delta_{[2]}}}\right)}$ expected total queries.
\end{restatable}

In the proof, we will work with a success probability of $99/100$ for simplicity, and the success probability can be boosted from $1/2+\Omega(1)$ with the same asymptotic query complexity with no additional adaptive rounds (by running parallel copies). 
Limited by space, we give only give the technical overview and ideas in this section, and defer the full proof to \Cref{sec:round-lb-quantum-oracle}.

\subsection{Detailed technical overview for the lower bound}
\label{subsec:technical-overview-main}
We gave a high-level overview in \Cref{sec:intro}, and we extend that discussion to a more detailed one here.
When $\Delta=O(1)$, we want $\Omega(n\log{n})$ query lower bound for single-round quantum algorithms with constant success probability.
By \Cref{sec:classical-adversarial-inadequacy-main}, the adversarial instances used in classical bandits cannot be used to prove the desired lower bound against quantum algorithms. 
Apart from the challenges in adversarial distribution, we also discuss the challenges in terms of the \emph{techniques}.
Classical bandit lower bounds heavily rely on information-theoretic tools, e.g., Kullback-Leibler (KL) divergence and Fano's inequality, to establish the ``knowledge'' the algorithm could gain over the samples. 
In the quantum setting, however, we do not receive classical random samples; instead, we apply unitary transformations to quantum states.
Indeed, if we could apply classical information-theoretic tools, we would be getting $\Omega(n \log n / \Delta^2)$ lower bound for the classical adversarial instance, contradicting the $O(n/\Delta)$ single-round quantum algorithms presented in \Cref{sec:classical-adversarial-inadequacy-main}.
Therefore, to establish single-round query lower bounds, we will need to look into \emph{quantum techniques}.

\paragraph{Quantum lower bound techniques: adversary vs. polynomial method.}
There are two primary frameworks for proving query lower bounds in quantum algorithms: the quantum adversary method and the polynomial method (\cite{de2019quantum}). 
The quantum adversary method can sometimes lead to tighter bounds for specific state-conversion problems. 
However, the adversary argument in its original form is inherently \emph{adaptive}.
At a high level, the frame establishes lower bounds by arguing that the maximum possible ``progress'' that any unitary operation can achieve sequentially in a single step is upper-bounded as a function of the queries.
This is similar to the adversary argument we use in the classical setting for deterministic algorithms: at first, before we look at the data, the algorithm states that for different inputs are indistinguishable; in each round, we argue that the ``indistinguishability'' can only drop by a certain amount, which gives a query lower bound.
However, the adaptivity is built into the original form of the adversary argument.
Although we do \emph{not} rule out applications of method to non-adaptive algorithms using more involved arguments, it is not immediately clear how to use such a method to establish single-round query lower bounds for our purposes.

\paragraph{The polynomial method and application to quantum MAB.}
At a high level, the polynomial method proves lower bounds by connecting the number of queries made to a quantum oracle with the minimum degree of a polynomial required to represent the algorithm (\cite{BealsBCMW01}).
Therefore, if the polynomial contains any ``jump'', i.e., a large numerical difference between output values, the degree of the polynomial must be sufficiently large, which in turn gives query lower bounds.
In the quantum MAB context, a core idea is to use the \emph{output probability} as the numerical value of the polynomial. 
Because the single-round algorithm is \emph{non-adaptively}, its output probability on any given arm can be described by a polynomial taking the amplitude $p$ as input. 
Furthermore, for single-round algorithms, the probabilities of outputting sub-optimal arms are similar, while the probability of outputting the best arm should be high enough to ensure the overall success probability. 
Therefore, there should be a relatively large change in the success probability when the amplitude changes by $\Delta$, and it looks promising to use the polynomial method.

\paragraph{Why sub-optimal arms with different amplitudes matter.}
There is still one missing piece in our argument: since the instances with the same ``background means'' cannot work, how is our argument going to use this fact?
The catch is as follows: if all sub-optimal arms share the exact same amplitude/mean $p$, the polynomial to present the algorithm only needs to be small at \emph{one specific point}.
As such, a low-degree polynomial can easily drop to nearly zero at a single point and inflate to $0.99$ over a distance of $\Delta$, and a degree of $O(1/\Delta)$ should suffice. 
From a polynomial method perspective, this is also the reason we cannot use suboptimal arms with the same amplitude.

To bypass the challenge, we draw the mean of every sub-optimal arm independently and uniformly from the interval $[1/4, 1/2]$. 
Because the single-round algorithm must commit to its queries in advance, it cannot know the specific realization of these background means. 
Therefore, by permutation symmetry, the output probability for any of the suboptimal arms should be around $1/n$.
In other words, the success probability polynomial is forced to maintain a uniformly low numerical value across the \emph{entire interval}. 
This rigidity property is exactly what forces the polynomial to have a high degree to support the required probability jump.

\paragraph{Overview of the lower bound analysis.}
We now give the outline steps for our main lower bound analysis before proceeding with the proof. 
\begin{enumerate}[leftmargin=12pt]
    \item \textbf{Mapping the out probability to polynomials:} we first map the output probability for each arm with the choice of amplitude $p$ as a \emph{marginal expected probability} over the coordinates of the algorithm. In other words, we define polynomial $P_i(p)$ as the average probability over the choice of other coordinates such that the algorithm outputs $i$ with amplitude $p$.
    \item \textbf{Finding the set of arms with low output probability over $[1/4,1/2]$.} 
    Ideally, we would want to establish the cumulative output probability over $[1/4,1/2]$ to be around $O(1/n)$ for all the suboptimal arms using the single-round condition. However, it turns out such a claim might be too strong, and we can only do this for a constant fraction of arms using a Markov bound argument.
    \item \textbf{The output probability anywhere on the interval:} We then use the ``distributed'' values of the amplitudes for the sub-optimal arms to prove that a polynomial cannot have ``sudden spikes'' in the entire interval \emph{at any point}. 
    In other words, since the total mass over a range is low and the degree of the polynomial is $d$, the polynomial is ``squashed,'' forcing its peak anywhere inside the $[1/4,1/2]$ interval to be bounded by $O(d^2/n)$. 
    \item \textbf{Bounding the tail limits for low-degree polynomials:} To jump from this heavily squashed numerical value inside the interval to $\ge 0.99$ with only $\Delta$ increase in the input value, the polynomial's tail must grow very fast. We prove that this would require a high-degree polynomial, i.e., the degree satisfies $d = \Omega(\log n / \sqrt{\Delta})$, along with other constraints.
\end{enumerate}
The above steps will lead to the $\Omega(n\log{n}/\sqrt{\Delta})$ lower bound. 
Furthermore, we can use the interval range of $[0,1]$ to bound the slope of the polynomial by $d = \Omega(1/\Delta)$.
A single-round algorithm must allocate an expected $q \ge d/2$ queries to each of the $n$ arms, taking the maximum of these required degrees yields the final $\Omega\left(\frac{n}{\Delta} + \frac{n \log n}{\sqrt{\Delta}}\right)$ total query complexity limit.

%% file: sections/main-algorithm.tex
\section{Query-optimal Algorithm with \texorpdfstring{$\logstar(n)$}{logstarn} Rounds}
\label{sec:mild-adaptivity-alg-main}

In this section, we present our algorithm that finds the best arm using $O\!\paren{\frac{n}{\Delta}\log(1/\delta)}$ queries with probability at least $1-\delta$.
In fact, our algorithm is more general: it is a quantum top-$k$ identification algorithm that runs in only $\ceil{\logstar(n)}+1$ adaptive rounds and uses $O\!\paren{\frac{n}{\Delta}\log(k/\delta)}$ total quantum queries.
The algorithm follows an aggressive-elimination framework inspired by the classical batched algorithm of \citet{Agarwal0AK17}, but two ingredients distinguish it from the classical version.
First, we replace classical sampling with quantum amplitude estimation, which gives a \emph{quadratic} improvement in the dependence on the gap parameter $\Delta$.
Second, and crucially for our round complexity, we show below that this quantum estimation subroutine can itself be implemented in a single adaptive round, so that an entire batch of arms can be estimated in parallel within one round of the outer algorithm.

\paragraph{A non-adaptive quantum estimator.}
The following lemma, based on Theorem 3 of \citet{montanaro2015quantum}, shows that the quantum estimation subroutine $\mathtt{QE}$ requires only a single round of adaptivity.

\begin{lemma}
    \label{lem:qe-non-adaptive}
    There exists a constant $C_1 > 1$ for which the following holds.
    For any weak quantum oracle $\Ocal_i$ and any $\epsilon, \delta \in (0,1)$, there is a quantum estimator $\mathtt{QE}(\Ocal_i, \epsilon, \delta)$ that returns an estimate $\hat{p}_i$ of $p_i$ satisfying $\Pbb\paren{|\hat{p}_i - p_i| \geq \epsilon} \leq \delta$ using only $1$ round of adaptivity and at most $(C_1/\epsilon)\log(1/\delta)$ queries to $\Ocal_i$ and $\Ocal_i^\dag$.
\end{lemma}

Our top-$k$ identification algorithm is given in \Cref{alg:agressive-elimination}.
The algorithm proceeds in rounds: in round $r$, it estimates the mean reward of every surviving arm in parallel using the non-adaptive quantum estimator $\mathtt{QE}$ from \Cref{lem:qe-non-adaptive}, then eliminates a carefully chosen fraction of the lowest-scoring arms.
The schedule is parameterized by sequences $\beta_r$ and $\gamma_r$ that grow super-exponentially in $r$, so that the surviving population shrinks doubly-exponentially across rounds, yielding $\logstar$-many rounds in total.
The overall structure mirrors the classical batched algorithm of \citet{Agarwal0AK17}; however, the \emph{notion} of an adaptive round is fundamentally different in the quantum setting (\Cref{def:round-of-adaptivity}), and we use the quantum estimator $\mathtt{QE}$ in place of classical sampling.

\begin{algorithm}[t]
    \caption{\label{alg:agressive-elimination} $\textsc{AggressiveElimination}(S_1, k, \delta, \Delta)$}
    \begin{algorithmic}[1]
        \Statex \textbf{Inputs:} the set $S_1$ of all $n$ arms, number of desired top items $k$, confidence $\delta \in (0,1)$, and a lower bound on the gap parameter $\Delta \leq \Delta_{[k]}$.
        \Statex \textbf{Parameters:} $\beta_1 = 4$, $\gamma_1 = 2^{4}$, and $\Gamma_0 := 1$. For $r \geq 2$, define $\beta_r := 2^{\beta_{r-1}}$, $\gamma_r := 2^{\beta_r}/2^{r-1}$, and $\Gamma_r := \prod_{\ell=1}^{r} \gamma_\ell$.
        \For{$r = 1, 2, 3, \dots$}
        \If{$\frac{\card{S_1}-k}{\Gamma_{r-1}} < 3k$} \Comment{Final processing phase}
        \State\label{line:final-processing} For each $\arm_i \in S_r$, run $\mathtt{QE}\paren{\Ocal_i, \Delta/4, \delta/(20k)}$ in parallel and obtain $\ptilde_i$.
        \State \Return the $k$ arms in $S_r$ with the highest $\ptilde_i$ values.
        \Else \Comment{Elimination round}
        \State For each $\arm_i \in S_r$, run $\mathtt{QE}\paren{\Ocal_i, \Delta/4, 2^{-(\beta_r + \log(20k\cdot 2^r/\delta))}}$ in parallel and obtain $\ptilde_i$.
        \State Sort arms in $S_r$ in decreasing order of $\ptilde_i$ and let $S_{r+1}$ be the top $k + \lceil \frac{\card{S_1}-k}{\Gamma_r} \rceil$ of them.
        \EndIf
        \EndFor
    \end{algorithmic}
\end{algorithm}

\FloatBarrier

We analyze \Cref{alg:agressive-elimination} along three axes: round complexity, correctness, and query complexity.
Limited by space, we analyze these aspects as in \Cref{lem:rounds-aggressive-elimination,lem:final-correctness-proof,lem:query-complexity} in \Cref{sec:mild-adaptivity-alg}.

\begin{restatable}{theorem}{MainAlgorithm}
    \label{thm:main-upper-bound}
    Given $n$ arms with weak quantum oracles $\Ocal_1,\dots,\Ocal_n$, an integer $k \in [n]$, a confidence parameter $\delta \in (0,1)$, and a known lower bound $\Delta \leq \Delta_{[k]}$ on the gap parameter, \Cref{alg:agressive-elimination} returns the set $S^*$ of the top $k$ arms with probability at least $1-\delta$, using at most $\ceil{\logstar(n)}+1$ adaptive rounds and $O\!\paren{\frac{n}{\Delta}\log(k/\delta)}$ quantum queries.
\end{restatable}

\paragraph{Comparison with classical algorithms and our lower bounds.}
It is instructive to place \Cref{thm:main-upper-bound} side-by-side with the classical batched best-arm identification result of \citet{Agarwal0AK17} and with the single-round quantum lower bound established in \Cref{sec:round-lb-quantum-oracle-main}.
For top-$k$ identification with classical samples, \citet{Agarwal0AK17} showed that $\Theta(\logstar(n))$ rounds are both necessary and sufficient to attain the worst-case sample complexity $O\!\paren{\frac{n}{\Delta^2}\log(k/\delta)}$. \Cref{thm:main-upper-bound} matches their round complexity exactly, while replacing the classical $1/\Delta^2$ dependence by the quantum $1/\Delta$ dependence, i.e., a full quadratic speedup in the gap parameter at no cost in adaptivity. 
Compared with our lower bound \Cref{thm:quantum-lower-bound}, our algorithm implies that if we allow \emph{a few} adaptive rounds, we will be able to overcome the query complexity barrier.

%% file: sections/conclusion.tex

\section{Conclusion} 
We studied quantum best arm identification under stringent constraints on adaptivity, motivated by the substantial per-round overhead of state preparation and classical--quantum communication on near-term quantum hardware.
On the lower bound side, we proved that any non-adaptive quantum algorithm requires $\Omega(n\log n)$ queries when $\Delta_{[2]} = O(1)$, establishing a strict separation between adaptive and non-adaptive quantum algorithms and ruling out any direct quantum analogue of classical non-adaptive bandit lower bound techniques. Our argument relies on the polynomial method, which to our knowledge is its first use for proving adaptivity lower bounds in quantum bandits and may be of independent interest.
On the algorithmic side, we gave an aggressive-elimination algorithm that identifies the top-$k$ arms with $O\!\paren{(n/\Delta)\log(k/\delta)}$ queries in only $\ceil{\logstar(n)}+1$ rounds, matching the round complexity of the classical batched algorithm of \citet{Agarwal0AK17} while retaining the full quadratic quantum speedup in the gap parameter.

Several natural directions remain open. Our current lower bound for single-round algorithm is dependent on $\Omega(\frac{n\log{n}}{\sqrt{\Delta_{[2]}}})$, which means the lower bound is only as strong as the classical counterpart when $\Delta_{[2]}=\Theta(1)$. 
It is intriguing to see whether the square root factor is a technical artifact or if it has deeper structural reasons. 
The multi-round lower bound is a technically challenging open direction: in \Cref{rmk:single-round-technical-barrier}, we discuss why it is at least not immediate to extend our framework to multi-round lower bounds. 
At a high level, to use the polynomial method for multi-round lower bounds, we will need novel technical ideas to connect worst-case and average-case query complexity for \emph{each} arm.
Finally, exploring the round-of-adaptivity aspect to other quantum MAB problems, e.g., regret minimization in quantum MAB, is another interesting direction to pursue.

%% file: appendix/alg-fixed-background.tex
\section{Details of the Algorithm and Analysis in \texorpdfstring{\Cref{sec:classical-adversarial-inadequacy-main}}{ref}}
\label{sec:classical-adversarial-inadequacy}
In this section, we provide the algorithms and the analysis for the results in \Cref{sec:classical-adversarial-inadequacy-main}.

\subsection{An algorithm for the ``hard distribution'' with known \texorpdfstring{$p$}{p}}
\label{subsec:known-background-mean}

Recall the main lemma in this statement as follows.
\AlgAgainstHardDistFixedP*
\begin{proof}
The algorithm is defined as follows:

\begin{tbox}
\textbf{An algorithm against the distribution $\mathcal{D}_n^{\Delta, p}$}
\begin{enumerate}
    \item Compute angle $\theta_p = \arcsin(\sqrt{p})$.
    \item For each $\arm_i$ with quantum oracle $\calO_i$, execute the following process \emph{in parallel}:
    \begin{enumerate}
        \item For $T=O(\log(1/\delta))$ independent iterations \emph{in parallel}:
        \begin{enumerate}
            \item Apply the oracle $\calO_i$ to the initial state $\rket{0}$.
            \item Apply rotation matrix $R_y(-2\theta_p)$ to the quantum state.
            \item Measure the state in the computational basis.
        \end{enumerate}
        \item If any of the $T$ iterations yields the outcome $\rket{1}$, \textbf{return} $i$ as the best arm.
     \end{enumerate}
\end{enumerate}
\end{tbox}

It is straightforward to see that the total query complexity of the algorithm is $O(n \log(1/\delta))$, as we make at most $O(\log(1/\delta))$ queries to the quantum oracle. 
Furthermore, since we process all arms in parallel, the algorithm converges in a single round.
Our focus is on proving the correctness.

For an arm with weak quantum oracle $\calO_i$ for $\arm_i$, we can view the state as a rotation in the two-dimensional subspace $\calO_i \rket{0} = \sqrt{1-p_i}\rket{0} + \sqrt{p_i}\rket{1}$.
As such, we can also write $\calO_i$ as a rotation matrix $R_y(2\theta_i)$ such that $\theta_i = \arcsin(\sqrt{p_i})$.

Since $p$ is a fixed parameter known to the algorithm, we can compute the angle $\theta_p = \arcsin(\sqrt{p})$ and construct a circuit to represent the inverse unitary operator $U_p^\dagger = R_y(-2\theta_p)$.
For each $\arm_i$, we can then define the composite unitary operation $\calA_i = U_p^\dagger \calO_i$. 
Applying $\calA_i$ to the initial state $\rket{0}$ yields two possible outcomes:
\begin{itemize}
    \item If $\arm_i$ is sub-optimal ($p_i = p$): The inverse unitary will rotate the state back to $\rket{0}$, i.e.,
    \begin{align*}
        \calA_i\rket{0} = R_y(-2\theta_p) R_y(2\theta_p) \rket{0} = \rket{0}.
    \end{align*}
    As such, when we measure $\calA_i$, the probability for us to measure $\rket{1}$ is $0$. Therefore, if the arm has mean $p_i=p$, we will never report it falsely as the best arm.
    
    \item If $\arm_i$ is optimal ($p_i = p+\Delta$): In this case, we argue that we have $\Omega(1)$ probability to measure $\calA_i$ to $\rket{1}$. Note that after the rotation, the state still has a residual angle $\gamma$, i.e.,
    \begin{align*}
        \calA_i\rket{0} = R_y\big(2(\theta_{p+\Delta} - \theta_p)\big) \rket{0} = \cos(\gamma)\rket{0} + \sin(\gamma)\rket{1},
    \end{align*}
    where $\gamma = \arcsin(\sqrt{p+\Delta}) - \arcsin(\sqrt{p})$. For the optimal arm, because we assume $\Delta = O(1)$ and $p < 1-\Delta$, we have $\gamma = \Omega(1)$. 
Therefore, the probability of measuring $\rket{1}$ in a single iteration is $\sin^2(\gamma) = \Theta(1)$. Over $T = \Theta(\log(1/\delta))$ independent iterations, the probability that the optimal arm to have at least a single $\rket{1}$ is at least $1 - (1-\sin^2(\gamma))^T \ge 1-\delta$.
\end{itemize}
Combining the above cases gives us the desired statement for \Cref{lem:alg-against-hard-dist-fixed-p}.
\end{proof}

\subsection{An algorithm for the ``hard distribution'' with unknown \texorpdfstring{$p$}{p}}
\label{subsec:unknown-background-mean}
The distribution $\widetilde{\mathcal{D}}_n^{\Delta}$ was described in \Cref{sec:classical-adversarial-inadequacy-main}.
We recall the lemma statement for algorithms against this distribution.

\AlgAgainstHardDistUnknownP*

\begin{proof}
The basic idea is to group the arms in pairs using an arbitrary order, and conduct destructive SWAP test for each of the pairs. For simplicity, we group the arms based on their indices in the following algorithm.

\begin{tbox}
\textbf{An algorithm against the distribution $\widetilde{\mathcal{D}}_n^{\Delta}$}
\begin{enumerate}
    \item Define a set of adjacent pairs of arms 
    \[E = \{(\arm_1, \arm_2), (\arm_2, \arm_3), \dots, (\arm_{n-1}, \arm_{n}), (\arm_n, \arm_1)\}.\]
    \item For each pair $(\arm_i, \arm_j) \in E$, execute the following process \emph{in parallel}:
    \begin{enumerate}
        \item For $T=O(\log(1/\delta))$ independent iterations \emph{in parallel}:
        \begin{enumerate}
            \item Query the quantum oracles $\calO_i$ and $\calO_j$ to prepare the joint state $\calO_i\rket{0} \otimes \calO_j\rket{0}$.
            \item Perform the destructive SWAP test on the two registers.
        \end{enumerate}
        \item If any of the $T$ iterations measures to the anti-symmetric outcome (i.e., measuring $\rket{11}$), flag the pair $(i, j)$.
    \end{enumerate}
    \item \textbf{Return} the unique $\arm_i$ such that both pairs $(i-1, i)$ and $(i, i+1)$ are flagged. 
\end{enumerate}
\end{tbox}

Again, it is easy to see that the algorithm proceeds with $O(n\log(1/\delta))$ queries and a single round. We prove the correctness as follows.

For the destructive SWAP test on two pure states $\rket{\psi}$ and $\rket{\phi}$, the probability to get the anti-symmetric result $\rket{11}$ is exactly $\frac{1}{2}(1 - |\langle \psi | \phi \rangle|^2)$.
For a test between two sub-optimal arms, because they share the same unknown parameter $p$, their generated pure states are identical, i.e., $\calO_i\rket{0} = \calO_j\rket{0}$. 
Therefore, we have $|\langle \calO_i\rket{0} | \calO_j\rket{0} \rangle|^2=1$, and the probability of observing the $\rket{11}$ outcome is $\frac{1}{2}(1 - 1) = 0$. 
Consequently, any pair containing two sub-optimal arms will never be flagged in the algorithm.

Conversely, consider a test between the optimal arm and a sub-optimal arm ($p_i = p+\Delta$ and $p_j = p$). Since $|\langle \calO_i\rket{0} | \calO_j\rket{0} \rangle|^2 = \cos^2(\eta)$ where $\eta$ is the angle between the two state vectors, the probability of observing the $\rket{11}$ outcome is:
\begin{align*}
    \frac{1}{2}\big(1 - |\langle \calO_i\rket{0} | \calO_j\rket{0} \rangle|^2\big) = \frac{1}{2}\big(1-\cos^2(\eta)\big).
\end{align*}
Since $\Delta = \Theta(1)$ and $p \in [\Delta, 1-\Delta]$, we have $\eta=\Omega(1)$. 
The probability of observing an anti-symmetric outcome in a single iteration is $\Theta(1)$.
After $T = \Theta(\log(1/\delta))$ iterations, the probability that this pair to give at least one $\rket{11}$ outcome is at least $1 - \delta/2$.

Finally, observe that there are \emph{exactly two} pairs that can have one sub-optimal arm and one optimal arm in our construction, which means we will return the correct arm with probability at least $1-\delta$, as desired.
\end{proof}

\Cref{lem:alg-against-hard-dist-fixed-p,lem:alg-against-hard-dist-unknown-p} showed that we cannot hope to use the hard instances in classical bandits to prove round lower bounds for quantum MAB.

%% file: appendix/lower-bound.tex
\section{Details of the One-round Lower Bound in \texorpdfstring{\Cref{sec:round-lb-quantum-oracle-main}}{sec}}
\label{sec:round-lb-quantum-oracle}
We now provide the details for the one-round lower bound in \Cref{sec:round-lb-quantum-oracle-main}; we start with recalling the theorem statement.
\MainLowerBound*

As discussed, we will work with a success probability of $99/100$ for simplicity, as the lower bound against the general $1/2+\Omega(1)$ success probability can be straightforwardly obtained via standard probability amplification argument without any additional adaptive round.

\subsection{Tools from the polynomial method}
\label{subsec:polynomial-method-tools}
Our lower bound proof relies on several tools from the approximation theory of bounded polynomials.
For a general view of this field and the corresponding proofs, we refer the reader to \citet{borwein2012polynomials}.

The following inequalities relates upper bounds to the derivative of a bounded polynomial to its degree.
Markov's inequality relates the maximum possible derivative of a polynomial to its maximum absolute value over a bounded interval, and Bernstein's inequality bounds this maximum slope in the interior of its domain.
One can look into \citet{borwein1994markov} for details.

\begin{lemma}[Markov's Inequality for Polynomials] \label{lemma:markov_poly}
Let $Q(x)$ be a real polynomial of degree at most $d$. 
If the absolute value of the polynomial is bounded by $M$ on an interval of length $|L|$, i.e., $\max_{x \in L} |Q(x)| \le M$, then for any $x\in L$, its derivative is bounded by
\begin{equation*}
    |Q'(x)| \le \frac{2d^2}{|L|} M.
\end{equation*}
\end{lemma}

\begin{lemma}[Bernstein's Inequality for Polynomials] \label{lemma:bernstein}
Let $Q(x)$ be a real polynomial of degree at most $d$. 
If the absolute value of $Q(x)$ is globally bounded by $M$ on the standard interval $[-1, 1]$, i.e., $\max_{x \in [-1, 1]} |Q(x)| \le M$, then for any interior point $x \in (-1, 1)$, its derivative is bounded by:
\begin{equation*}
    |Q'(x)| \le \frac{d \cdot M}{\sqrt{1-x^2}}
\end{equation*}
\end{lemma}

The next tool bounds how fast any bounded polynomial can possibly grow once it leaves its bounded interval. 

\begin{lemma}[Chebyshev's Extremal Theorem] \label{lemma:chebyshev_extremal}
Let $Q(x)$ be a real algebraic polynomial of degree at most $d$. If the absolute value of $Q(x)$ is bounded by a constant $M > 0$ everywhere on the standard interval $[-1, 1]$, i.e.,
\begin{equation*}
    \max_{x \in [-1, 1]} |Q(x)| \le M
\end{equation*}
then for any point $x^*$ strictly outside the interval ($|x^*| > 1$), its absolute value is rigidly bounded by:
\begin{equation*}
    |Q(x^*)| \le M \cdot |T_d(x^*)|
\end{equation*}
where $T_d(x)$ is the Chebyshev polynomial of the first kind of degree $d$.
\end{lemma}

The following lemma is a standard property of Chebyshev polynomials that bounds the exponential growth outside the interval $[-1, 1]$. 
This lemma, combined with Chebyshev's extremal theorem, is the driving factor for the logarithmic rate in our lower bound. 

\begin{lemma}[Growth Rate of Chebyshev Polynomials] \label{lemma:chebyshev_growth}
Let $T_d(x)$ be the Chebyshev polynomial (of the first kind) of degree $d$. For any $\gamma \ge 0$, we have $T_d(1+\gamma) \le \exp\left(d\sqrt{2\gamma}\right)$.
\end{lemma}
\begin{proof}
The proof of this statement is standard, and we include it for the sake of completeness.
For any $x \ge 1$, the Chebyshev polynomial of the first kind can be exactly evaluated using the hyperbolic trigonometric identity $T_d(x) = \cosh(d \operatorname{arccosh}(x))$. We first upper bound the inner term $\operatorname{arccosh}(1+\gamma)$. Using the standard logarithmic definition of the inverse hyperbolic cosine, we have,
\begin{equation*}
    \operatorname{arccosh}(1+\gamma) = \ln\left(1+\gamma + \sqrt{(1+\gamma)^2 - 1}\right) = \ln\left(1+\gamma + \sqrt{\gamma^2+2\gamma}\right)
\end{equation*}
We claim that for all $\gamma \ge 0$, $\operatorname{arccosh}(1+\gamma) \le \sqrt{2\gamma}$. Let $f(\gamma) = \sqrt{2\gamma} - \operatorname{arccosh}(1+\gamma)$. Taking the derivative with respect to $\gamma$ leads to
\begin{equation*}
    f'(\gamma)  = \frac{1}{\sqrt{2\gamma}} - \frac{1}{\sqrt{\gamma^2+2\gamma}}.
\end{equation*}
Since $\gamma^2+2\gamma \ge 2\gamma$ for all $\gamma \ge 0$, we always have $\sqrt{\gamma^2+2\gamma} \geq \sqrt{2\gamma}$, which implies $f'(\gamma) \ge 0$. 
Since $f(0)=0$ and $f'(\gamma) \ge 0$ for all $\gamma > 0$, the function is monotonously non-decreasing, and hence $f(\gamma) \ge 0$ for all $\gamma \ge 0$. 
Moving terms around gives us $\operatorname{arccosh}(1+\gamma) \le \sqrt{2\gamma}$, as desired.

Substituting this bound into the hyperbolic cosine evaluation of $T_d(1+\gamma)$ and noting that the $\cosh(z)$ function is monotonically increasing on $z \in [0, \infty)$, we obtain:
\begin{equation*} 
    T_d(1+\gamma) \le \cosh\left(d\sqrt{2\gamma}\right).
\end{equation*}
Finally, using the definition $\cosh(z) = \frac{\exp(z) + \exp(-z)}{2}$, it holds that for any $z \ge 0$, $\cosh(z) \le \exp(z)$ (since $\exp(-z) \le \exp(z)$ for $z \ge 0$), which implies
\begin{equation*}
    T_d(1+\gamma) \le \exp\left(d\sqrt{2\gamma}\right),
\end{equation*}
which is as desired by the proof.
\end{proof}

\subsection{The lower bound analysis}
We build our hard instance family and use the polynomial-based tools in \Cref{subsec:polynomial-method-tools} to prove \Cref{thm:quantum-lower-bound} in this section.

\paragraph{The hard instance family.}
We first give the formal description of the instance distribution and the lower bound proof. 
Fix any gap parameter $\Delta \in \left[\frac{2\ln n}{n}, \frac{1}{4}\right)$, our hard input distribution is defined based on the parameter $\Delta$ and a collection of background arms sampled from interval $L = [1/4, 1/2]$.

\begin{tbox}
\textbf{Distribution $\mathcal{D}_{n}^{\Delta}$:} A hard input distribution on $n$ coins for finding the best arm.
\begin{itemize}
    \item Sample an index $i^* \in [n]$ uniformly at random.
    \item Let $p_{i^*} = 1/2 + \Delta$.
    \item For any $i \neq i^*$ in $[n]$, sample $p_i$ independently from the uniform distribution $\mathcal{U}(L)$.
    \item Return the coins $[n]$ with biases $\{p_i\}_{i=1}^n$.
\end{itemize}
\end{tbox}
By Yao's minimax principle, to establish a lower bound on the expected query complexity of any randomized quantum algorithm, it suffices to lower bound the query complexity of deterministic quantum algorithms with success probability of at least $0.99$ over instances drawn from $\mathcal{D}_n^\Delta$.
Therefore, we focus on deterministic algorithm for the rest of the proof.

\paragraph{Technical observations between $\Delta$ and $\Delta_{[2]}$.}
It is straightforward to see that in any instance sampled from $\mathcal{D}_{n}^{\Delta}$, since the maximum possible amplitude of the background arms is strictly bounded by $1/2$, the optimal arm is uniquely $i^*$.
As such, finding the best arm in this family of instances is equivalent to determining the index $i^*$.   
It is easy to check that $\Delta_{[2]} \ge \Delta$. 
On the other hand, we want to provide an \emph{upper bound} on $\Delta_{[2]}$ as a function of $\Delta$, so that we can directly work on a \emph{lower bound} with parameter $\Delta$.
The following lemma guarantees that for the parameter regime we picked in our instance family ($\Delta \ge \frac{2\ln n}{n}$), we have $\Delta_{[2]}\leq O(\Delta)$ with high probability.

\begin{lemma}
\label{lem:gap_concentration}
For $n \ge 2$ and $\Delta \ge \frac{2\ln n}{n}$ as prescribed in $\mathcal{D}_{n}^{\Delta}$, with probability at least $1 - \frac{1}{n^2}$ over the randomness of the instance family, the instance gap $\Delta_{[2]}$ satisfies
\begin{align*}
    \Delta \leq \Delta_{[2]} \leq 2\Delta.
\end{align*}
\end{lemma}
\begin{proof}
The lower bound $\Delta_{[2]} \geq \Delta$ holds deterministically according to our discussions above. Therefore, we focus on the upper bound direction.
To this end, we first observe that the event $\Delta_{[2]} > 2\Delta$ occurs only if the amplitudes of all $n-1$ background arms fall into the sub-interval $[1/4, 1/2 - \Delta]$. 
Since the distribution of amplitudes is uniform, the probability for an arm to have an amplitude more than $1/2-\Delta$ in one draw is $4\Delta$. Therefore, we have
\begin{align*}
    \Pr\paren{\text{no arm has amplitude more than } 1/2-\Delta} & \leq (1 - 4\Delta)^{n-1}\\
    &\leq \exp\paren{-4\Delta(n-1)}.
\end{align*}
Since $n \ge 2$, we have $n-1 \ge n/2$, and with the condition that $\Delta \geq \frac{\log{n}}{n}$, we have
\begin{align*}
    \Pr\paren{\text{no arm has amplitude more than } 1/2-\Delta} \leq \exp\paren{-4 \left(\frac{2\ln n}{n}\right) \left(\frac{n}{2}\right)} \leq \frac{1}{n^2}.
\end{align*}
Therefore, with probability at least $1 - 1/n^2$, we have an arm with amplitude at least $1/2-\Delta$, which implies that the gap is at most $2\Delta_{[2]}$. 
\end{proof}

Conditioned on the high-probability event of \Cref{lem:gap_concentration}, proving lower bounds as a parameter for $\Delta_{[2]}$ is reduced to proving a lower bound with parameter $\Delta$.
We formalize this technical statement as follows.
\begin{lemma}
\label{lem:Delta-implies-Delta-2}
Suppose we can prove that any single-round quantum algorithm that finds the best arm with probability at least $99/100$ requires $Q = \Omega\paren{\min\left(n^{4/3}, \, \frac{n}{\Delta} + \frac{n \log n}{\sqrt{\Delta}}\right)}$ expected total queries. Then, \Cref{thm:quantum-lower-bound} will follow.
\end{lemma}
\begin{proof}
Let $\mathcal{E}$ be the event that $\Delta \leq \Delta_{[2]} \leq 2\Delta$. By \Cref{lem:gap_concentration}, $\Pr(\mathcal{E}) \geq 1 - 1/n^2$.
For the expected query complexity $\expect{Q}$, we have 
\begin{align*}
\expect{Q} &\geq \Pr(\mathcal{E}) \expect{Q \mid \mathcal{E}} \\
& \geq (1-1/n^2)\cdot \Omega\paren{\min\left(n^{4/3}, \, \frac{n}{\Delta} + \frac{n \log n}{\sqrt{\Delta}}\right)}\\
&= \Omega\paren{\min\paren{n^{4/3}, \, \frac{n}{\Delta_{[2]}} + \frac{n \log n}{\sqrt{\Delta_{[2]}}}}}, \tag{$1-1/n^2\geq 0.5$ for all $n\geq 2$ and $\Delta_{[2]}\leq 2\Delta$}
\end{align*}
which is as desired.
\end{proof}
We will focus on the bound as in \Cref{lem:Delta-implies-Delta-2} for the rest of the proof.

\paragraph{From success probability to polynomials.}
Next, we establish the equivalence between the success probability of the algorithm and low-degree polynomials.
Recall that we denote $\calA$ as a single-round quantum algorithm that, given an instance sampled from $\mathcal{D}_{n}^{\Delta}$, outputs the best arm correctly with probability at least $99/100$.
We let $Q$ be the total expected query complexity of $\calA$, and since $\calA$ is a single-round algorithm, its query allocation must be fixed in advance. 
Since we are working with deterministic algorithms, we can let $(q_1, \dots, q_n)$ be the queries for different arms, and we observe that
\begin{align*}
\sum_{i=1}^{n} q_i = Q.
\end{align*}

The algorithm interacts with an input instance characterized by a vector of amplitudes $\mathbf{p} = (p_1, \dots, p_n) \in [0, 1]^n$. 
We represent the probability of $\mathcal{A}$ outputting $\arm_i$ on input $\mathbf{p}$ as a real multivariate polynomial as follows.
\begin{align*}
    M_i(p_1, \dots, p_n) := \Pr\paren{\mathcal{A} \text{ outputs arm } i \mid p_1, \dots, p_n}.
\end{align*}
We want to work on univariate polynomials for different arms.
For each index $i \in [n]$, we define a univariate polynomial $P_i(p)$ as the \emph{expected marginal probability of $\mathcal{A}$ outputting arm $i$}, conditioned on the amplitude of the $i$-th slot is $p$.
Here, we study the \emph{average case} of the other coordinates, where the expectation is taken over the remaining $n-1$ slots being drawn independently from the interval background of arms, i.e., 
\begin{equation*}
    P_i(p) := \mathbb{E}_{\pB_{-i} \sim \calU(L)^{n-1}} \Bracket{M_i(p_1, \dots, p_{i-1}, p, p_{i+1}, \dots, p_n)},
\end{equation*}
where $\pB_{-i} = (p_1, \dots, p_{i-1}, p_{i+1}, \dots, p_n) \in [0,1]^{n-1}$ represents the amplitude vector of the arms other than $i$. 
Recall that $\calU(L)$ is the uniform distribution over the interval $L=[1/4,1/2]$, and $\calU(L)^{n-1}$ represents the product distribution over $n-1$ arms.
Note that the meaning of $P_i$ and $p_i$ are very different -- the former is used to denote the polynomial, and the second is used to denote the random variable for the amplitude in arm $i$.

By the extension of result of Beals, Buhrman, Cleve, Mosca, and de Wolf (\cite{BealsBCMW01}), we can observe that the polynomial $P_i(p)$ is a degree $2q_i$ polynomial after making $q_i$ queries to the quantum oracle.

\begin{proposition}
\label{prop:degree-bounds-with-queries}
Let $q_i$ be the number of queries that a single-round quantum algorithm assigns to arm $i$. The polynomial $P_i(p)$ for any $p$ has degree at most $2q_i$.
\end{proposition}
\begin{proof}
It is known from Lemma 2 of Buhrman, Cleve, de Wolf and Zalka \citep{buhrman1999bounds} that the probability of our quantum algorithm $\Acal$ to accept arm $i$ that makes $q_j$ queries to a quantum black-box with input $X_j$ can be written as a real-valued multilinear $N$-variate polynomial $\hat{M_i}(X_j)$ of degree at most $2q_j$, where $N$ is the number of binary inputs in $X$. 
In a Grover-style formulation, every rational amplitude $p_j$ of each arm $j$ can be formulated as $p_j = \frac{|X_i|}{N}$.
Since the choice of $N$ is arbitrary, when treating only $p_j$ of arm $j$ as inputs, $\hat{M_i}(X_j)$ can be reduced to $M_i(p_j; \pB_{-j})$ where its partial degree on $p_j$ is at most $2q_j$.
This holds for all real-value inputs $p_j$ since one can construct a rational sequence to approach every $p_j$ when $N \to \infty$.

Since the variables in $\pB_{-i}$ are drawn from independent distributions, the expectation of $M_i(p_i; \pB_{-i})$ over $\pB_{-i}$ acts as a linear integral operator that marginalizes over the background variables into scalar constants (and it does \emph{not} affect the polynomial in terms of $p_i$). 
Because integration over other independent variables only affects the coefficients and cannot increase the exponent of $p_i$, the resulting univariate marginal polynomial $P_i(p)$ has degree bounded by $2q_i$.
\end{proof}

Note that crucially, $q_i$ in \Cref{prop:degree-bounds-with-queries} is stated as the \emph{worst-case} query complexity on arm $i$.
This is where the proof relies on the single-round condition: 
once the algorithm has more than one round, it is unclear how to bound the expected number of queries on arm $i$ vs. in the worst case, i.e., the algorithm can look at the results in round 1 and decide to drastically increase the queries on arm $i$ in round 2. 
We have a more detailed discussion about this in \Cref{rmk:single-round-technical-barrier}.

\paragraph{Identifying a set of ``good'' coordinates.}
In this part, we identify a set of ``good'' coordinates $\Igood$ such that for any coordinate $i\in \Igood$, the following conditions hold:
\begin{itemize}
    \item $\mathbb{E}_{p\sim \calU(L)}\Bracket{P_i(p)} = 4\int_{1/4}^{1/2} P_i(p) dp$ is low, i.e., the polynomials on these coordinates should have low ``total mass'' on the interval $[1/4,1/2]$.
    \item $P_i(1/2+\Delta)\geq 0.9$, i.e., the polynomials on these coordinates will evaluate to large values on $1/2+\Delta$.
\end{itemize}
A formal statement is given as follows.
\begin{lemma}
\label{lem:guarantees-I-good}
There exists a set of coordinates $\Igood \subseteq [n]$, such that $\card{\Igood}\geq \frac{4}{5} n$, and for any $i\in \Igood$, there are
\begin{itemize}
    \item $\mathbb{E}_{p\sim \calU(L)}\Bracket{P_i(p)}\leq \frac{10}{n}$; and
    \item $P_i(\frac{1}{2}+\Delta)\geq \frac{9}{10}$.
\end{itemize}
\end{lemma}
\begin{proof}
We first identify a set of coordinates that satisfy the first bullet. 
To this end, we prove that $\sum_{i=1}^{n} \mathbb{E}_{p\sim \calU(L)}\Bracket{P_i(p)}=1$, which will allow us to use an averaging argument to prove the existence of a large set of coordinates with low $\mathbb{E}_{p\sim \calU(L)}\Bracket{P_i(p)}$ value. 
Since the algorithm must output an arm in the end, we can sum over the expected probabilities to obtain
\begin{align*}
    \sum_{i=1}^{n} \mathbb{E}_{p\sim \calU(L)}\Bracket{P_i(p)} &= \sum_{i=1}^n \mathbb{E}_{\mathbf{p} \sim \calU(L)^n} \Bracket{M_i(p_1, \dots, p_n)} \\
    &= \mathbb{E}_{\mathbf{p} \sim \calU(L)^n} \Bracket{\sum_{i=1}^n M_i(p_1, \dots, p_n)} = 1.
\end{align*}
By Markov's inequality, the number of arms with $\mathbb{E}_{p\sim \calU(L)}\Bracket{P_i(p)} > 10/n$ is less than $n/10$, as otherwise the total summation will be more than $n/10\cdot 10/n =1$, creating a contradiction.
In other words, let $\calI_0 = \{i \in [n] \mid \mathbb{E}_{p\sim \calU(L)}\Bracket{P_i(p)} \leq 10/n\}$, we have $|\calI_0| \ge 0.9n$.

Next, we find a set of coordinates whose $P_i(\frac{1}{2}+\Delta)$ values must be high. 
Recall that the index $i^*$ of the optimal arm is drawn uniformly at random from $[n]$, and its amplitude is fixed to $1/2+\Delta$. 
The overall expected success probability of the algorithm is at least $0.99$, which means
\begin{equation*}
    \Pr\paren{\text{output $i^*$}} = \sum_{i=1}^{n} \Pr\paren{\text{output $i$}\mid i^*=i}\cdot \Pr\paren{i^*=i} = \frac{1}{n} \sum_{i=1}^n P_i(1/2+\Delta) \geq 99/100.
\end{equation*}
As such, there must exists a set of coordinates $\calI_1$, such that $\card{\calI_1}\geq 0.9n$ for any $i\in \calI_1$, we have $P_i(1/2+\Delta)\geq 0.9$.
Otherwise, the success probability is at most 
\begin{align*}
    \frac{1}{n}\cdot (0.9n\cdot 0.9 + 0.1n) < 99/100,
\end{align*}
which creates a contradiction.

We define the set of ``good'' coordinates as $\Igood = \calI_0 \cap \calI_1$. 
By a union bound, we have
\begin{equation*}
    |\Igood| \ge n - \frac{n}{10} - \frac{n}{10} = \frac{4n}{5},
\end{equation*}
which is as desired by the lemma statement.
\end{proof}

\paragraph{Bound on the maximum value on the interval $[1/4,1/2]$.}
We now use the bounded expectation to restrict the maximum peak of $P_i(p)$ over the entire interval $L=[1/4, 1/2]$ for any good coordinate $i \in \Igood$ via Markov's inequality on polynomials.
A formal statement can be given as follows.

\begin{lemma}\label{lemma:markov_squash}
For any $i \in \Igood$, let $d_i$ be the degree of $P_i(p)$ and $M_i := \max_{p \in L} P_i(p)$. Then, $M_i \le \frac{40d_i^2}{n}$.
\end{lemma}
\begin{proof}
By Markov's inequality for polynomials (\Cref{lemma:markov_poly}), since $P_i(p)$ is a polynomial of degree at most $d_i$, its maximum absolute slope inside the background interval $L = [1/4, 1/2]$ (which has length $1/4$) is bounded by
\begin{align*}
    \max_{p \in L} |P_i'(p)| \le \frac{2d_i^2}{\card{L}} M_i = 8d_i^2 M_i.
\end{align*}

Suppose the polynomial reaches its peak of height $M_i$ at some point inside $L$. 
Because its maximum slope is bounded by $8d_i^2 M_i$, the polynomial must form a peak whose base width before hitting zero is at least $\frac{M_i}{\max |P_i'(p)|} \geq \frac{1}{8d_i^2}$.
Note that one side of this base width must lie in $L=[1/4, 1/2]$ wherever the peak is, since $\frac{1}{8d_i^2}<|L|=\frac{1}{4}$.
As $P_i(p) \ge 0$ for all $p \in [0,1]$, the integral area under this peak, strictly inside the interval $L$, is lower bounded by the area of a triangle with height $M_i$ and base width $1/(8d_i^2)$. 
Hence we have
\begin{align*}
    \int_{1/4}^{1/2} P_i(p) \, dp \ge \frac{1}{2} \cdot M_i \cdot \frac{1}{8d_i^2} = \frac{M_i}{16d_i^2}.
\end{align*}

On the other hand, since $i \in \Igood$, its expected value of the polynomial satisfies $\mathbb{E}_{p\sim \calU(L)}\Bracket{P_i(p)} \le 10/n$.
Recall that $\calU(L)$ is the uniform distribution over $L$ (which has length $1/4$), so the total integral area of $P_i(p)$ over $L$ is $\frac{1}{4} \mathbb{E}_{p\sim \calU(L)}\Bracket{P_i(p)} \le \frac{10}{4n} = \frac{5}{2n}$.
Therefore,
\begin{equation*}
    \frac{M_i}{16d_i^2} \le \frac{5}{2n}.
\end{equation*}
By reordering the terms above, we obtain that $M_i \leq \frac{40d_i^2}{n}$, which is as desired by the lemma statement.
\end{proof}

\paragraph{Lower bounding the degree of the polynomial.}

By \Cref{lemma:markov_squash}, we have established an upper bound $P_i(p) \le M_i \le \frac{40d_i^2}{n}$ on the polynomial across the entire background interval $L$ for any $i \in \Igood$. 
We will use this lemma to bound the required degree based outside the interval using \Cref{lemma:chebyshev_growth}.
The formal lemma statement is as follows.

\begin{lemma}\label{lemma:chebyshev_tail}
For any positive $\Delta \leq 1/4$ and any $i \in \Igood$,  $d_i = \Omega\paren{\min \paren{ n^{1/3}, \frac{1}{\Delta} + \frac{\log n}{\sqrt{\Delta}} } }$.
\end{lemma}
\begin{proof}
We use the extremal growth property of Chebyshev polynomials to prove the $\frac{\log n}{\sqrt{\Delta}}$ part of this lemma. 
In applying the extremal property, we map our background interval to the standard domain of Chebyshev polynomials. 
Let $\tilde{P}_i(x) := P_i\paren{\frac{x+3}{8}}$ be the shifted polynomial, such that the interval $p \in [1/4, 1/2]$ is mapped via an affine transformation to $x \in [-1, 1]$. 
Under this mapping, the target arm $p = 1/2 + \Delta$ maps to $x^* = 8(1/2+\Delta) - 3 = 1 + 8\Delta$. 
Recall that by \Cref{lemma:markov_squash}, we have $|\tilde{P}_i(x)| \leq M_i \le \frac{40d_i^2}{n}$ for all $x \in [-1, 1]$. 
By Chebyshev's extremal theorem (\Cref{lemma:chebyshev_extremal}), the maximum possible value of any such polynomial outside the interval is strictly bounded by the scaled Chebyshev polynomial $\tilde{P}_i(x^*) \le M_i \cdot T_{d_i}(x^*)$.

Using the bound in \Cref{lemma:chebyshev_growth} for any $\gamma \geq 0$, 
the Chebyshev polynomial evaluated at $1+\gamma$ is bounded by $T_{d_i}(1+\gamma) \leq \exp\paren{d_i\sqrt{2\gamma}}$. 
By plugging in $x^* = 1+8\Delta$, i.e., $\gamma = 8\Delta$, to the Chebyshev bound, we obtain
\begin{equation*}
    \tilde{P}_i(1+8\Delta) \le M_i \cdot \exp\paren{d_i\sqrt{2(8\Delta)}} \leq \frac{40d_i^2}{n} \cdot \exp\paren{4d_i\sqrt{\Delta}}.
\end{equation*}

On the other hand, since $i\in \Igood$, when evaluated at the $x^* = 1+8\Delta$ position, the polynomial must satisfy at least $0.9$ value, which gives us
\begin{equation*}
    \frac{40d_i^2}{n} \cdot \exp\paren{4d_i\sqrt{\Delta}} \geq 0.9.
\end{equation*}

By taking the logarithm on both sides, we obtain
\begin{equation*} \label{eq:log_bound}
    4d_i\sqrt{\Delta} \ge \log(n) - 2\log(d_i) - \log(40/0.9).
\end{equation*}

For $d_i \leq n^{1/3}$, the $\log(n)$ term strictly dominates the $2\log(d_i)$ term for sufficiently large $n$. As such, we obtain that $d_i\sqrt{\Delta} = \Omega(\log n)$, which gives us $d_i = \Omega\paren{\frac{\log n}{\sqrt{\Delta}}}$.

We now add the lower bound for the $\frac{1}{\Delta}$ part of this lemma by using Bernstein's inequality for polynomials and the mean value theorem (MVT). 
By \Cref{lemma:markov_squash}, the polynomial's value at the background boundary satisfies $P_i(1/2) \le M_i$. 
On the other hand, we know that the polynomial evaluated at the target coin must satisfy $P_i(1/2+\Delta) \ge 0.9$. 
By MVT, there exists an interior point $c \in (1/2, 1/2+\Delta)$ such that the derivative satisfies,
\begin{align*}
    P_i'(c) = \frac{P_i(1/2+\Delta) - P_i(1/2)}{\Delta} \ge \frac{0.9 - M_i}{\Delta} = \Omega\paren{\frac{1}{\Delta}}
\end{align*}
since $M_i = \calO(d_i^2/n) = o(1)$ for $d_i \leq n^{1/3}$.

On the other hand, since $|P_i(p)| \le 1$ globally on $[0, 1]$, we use Bernstein's inequality for polynomials (\Cref{lemma:bernstein}) to bound the interior derivative. 
To apply \Cref{lemma:bernstein}, we shift the domain $[0,1]$ to $[-1,1]$. 
Every interior point $p \in [1/2, 1/2+\Delta]$ where $\Delta \leq 1/4$ has a corresponding point $y_p \in [0, 2\Delta] \subseteq [0, 1/2]$ such that $y_p = 2p-1$ and $y_p \in [-1,1]$.
Let $\widetilde{P}_i(y) := P_i\left(\frac{y+1}{2}\right)$ be the shifted polynomial, which maintains the degree $d_i$ and satisfies $|\widetilde{P}_i(y)| \le 1$ globally on $[-1, 1]$. 

Now, we look at the special point $c\in [1/2, 1/2+\Delta]$ that attains the mean value theorem and the point $y_c$ after the affine transformation. Since $\Delta \le 1/4$, we have $y_c \in (0, 2\Delta) \subseteq (0, 1/2]$, which implies $\sqrt{1 - y_c^2} \ge \sqrt{1 - (1/2)^2} = \sqrt{3}/2 = \Theta(1)$. 
Therefore, applying \Cref{lemma:bernstein} gives us
\begin{align*}
    |\Ptilde_i'(y_c)| = O(d_i).
\end{align*}
Furthermore, since $\Ptilde_i$ is obtained by an affine transformation from $P_i$, we can apply chain rule to get $P_i'(p) = \frac{d}{dp}\widetilde{P}_i(2p - 1) = 2 \widetilde{P}_i'(2p - 1)$, which implies
\begin{align*}
    \card{P_i'(c)} = 2\card{\Ptilde_i'(y_c)} = \mathcal{O}(d_i).
\end{align*}
Moving around the terms, we have $\Omega(\frac{1}{\Delta}) \leq \card{P_i'(c)} \leq O(d_i)$, which implies that $d_i = \Omega\left(\frac{1}{\Delta}\right)$, as desired.
\end{proof}

We can now conclude the proof of \Cref{thm:quantum-lower-bound}.
\begin{proof}[Proof of \Cref{thm:quantum-lower-bound}]
Recall that by \Cref{prop:degree-bounds-with-queries}, the polynomial degree $d_i$ satisfies $d_i \le 2q_i$ where $q_i$ is the single-coin query budget allocated to arm $i$.
Because $\calA$ is a single-round deterministic algorithm, its query budget allocation is entirely non-adaptive, meaning the total global query complexity is exactly $\expect{Q} = Q = \sum_{i=1}^n q_i$. 

Since we established in \Cref{lemma:chebyshev_tail} that for any $i\in \Igood$, $d_i = \Omega\paren{\min\paren{n^{1/3}, \frac{1}{\Delta} + \frac{\log n}{\sqrt{\Delta}}}}$, we can sum the required queries over the arms in $\Igood$:
\begin{equation}
\label{equ:query-to-degree}
    Q = \sum_{i=1}^n q_i \ge \sum_{i\in \Igood} q_i \ge \frac{1}{2}\sum_{i\in \Igood} d_i \ge \frac{1}{2} |\Igood| \cdot \Omega\paren{\min\paren{n^{1/3}, \frac{1}{\Delta} + \frac{\log n}{\sqrt{\Delta}}}}.
\end{equation}
Since $|\Igood| \ge 0.8n$, we have
\begin{equation*}
    Q = \Omega\paren{\min\paren{n^{4/3}, \frac{n}{\Delta} + \frac{n \log n}{\sqrt{\Delta}}}}.
\end{equation*}
Note that we just proved the number of queries $Q$ has to be at least $\Omega\paren{\min\paren{n^{4/3}, \frac{n}{\Delta} + \frac{n \log n}{\sqrt{\Delta}}}}$, which implies that the expected query complexity is definitely at least as much for randomized algorithms (using Yao's minimax), and the bound holds for instances parameterized by \emph{any} $\Delta$. By \Cref{lem:Delta-implies-Delta-2}, this immediately implies the desired lower bound.
\end{proof}

\begin{remark}
\label{rmk:single-round-technical-barrier}
We briefly discuss the technical barriers to generalize the lower bound proof to multiple rounds.
The part that immediately breaks for multi-round algorithms is \Cref{equ:query-to-degree}, in which we can no longer claim $\sum_{i\in \Igood} q_i \ge \frac{1}{2}\sum_{i\in \Igood} d_i$.
For multi-round algorithms, the number of queries on each arm $i$ is no longer deterministic, and we have to bound $\expect{Q}=\sum_{i=1}^{n}\expect{q_i}$.
However, \Cref{prop:degree-bounds-with-queries} only applies for the \emph{worst case} of $q_i$, and the average case for $q_i$ cannot provide any information for $d_i$, i.e., 
\begin{align*}
    \sum_{i\in \Igood} \expect{q_i} \not\ge \frac{1}{2}\sum_{i\in \Igood} d_i
\end{align*}
in general. Indeed, when multiple rounds are allowed, the algorithm can look at the round 1 result, and drastically increase $q_i$ conditioning on the event. As such, generalizing the idea to multiple rounds faces significant challenge, which would require novel technical ideas to overcome.
\end{remark}

%% file: appendix/main-algorithm.tex
\section{Details of the Query-optimal Algorithm with \texorpdfstring{$\logstar(n)$}{logstarn} Rounds}
\label{sec:mild-adaptivity-alg}

\FloatBarrier
We give the full analysis of \Cref{alg:agressive-elimination} in this section.
We analyze \Cref{alg:agressive-elimination} along three axes: round complexity, correctness, and query complexity.

\paragraph{Round of adaptivity.} We first establish the bound on the number of adaptive rounds.
\begin{lemma}
    \label{lem:rounds-aggressive-elimination}
    \Cref{alg:agressive-elimination} ends in $\ceil{\logstar(n)}+1$ rounds.
\end{lemma}
\begin{proof}
    By construction, in any elimination round $r$ we have $\card{S_{r+1}} \le k + \lceil (n-k)/\Gamma_r \rceil$, so as long as $(n-k)/\Gamma_{r-1} \ge 3k$ the surviving non-optimal population shrinks by a factor of $\gamma_r = 2^{\beta_r}/2^{r-1}$.
    With $\beta_1 = 4$ and $\beta_r = 2^{\beta_{r-1}}$, an easy induction shows $\gamma_r \geq 2 \tower r$, where $2\tower r$ denotes the tower function (a tower of $r$ twos).
    Consequently,
    \begin{align*}
        \frac{n-k}{\Gamma_r} \;\leq\; \frac{n-k}{\prod_{\ell=1}^{r} 2\tower \ell} \;\leq\; \frac{n-k}{2\tower r}.
    \end{align*}
    The termination condition $(n-k)/\Gamma_{r-1} < 3k$ is therefore triggered as soon as $2\tower(r-1) > (n-k)/(3k)$, which happens for $r \leq \ceil{\logstar(n)}+1$. Adding the final processing round yields the claimed bound.
\end{proof}

\paragraph{Correctness.}
We now show that with probability at least $1-\delta$ the algorithm returns the set $S^*$ of the top $k$ arms.
In what follows, we write $\ptilde_i$ for the QE estimate of arm $i$ in the round under consideration, and $p_i$ for its true mean.
The following simple comparison lemma is the workhorse of both the elimination analysis and the final-phase analysis.
\begin{lemma}
    \label{lem:compare-two-arms-quantum}
    Let $\arm_i$ and $\arm_j$ be two arms with means satisfying $p_i - p_j \geq \Delta$, and suppose we run $\mathtt{QE}(\Ocal_i, \Delta/4, \delta')$ and $\mathtt{QE}(\Ocal_j, \Delta/4, \delta')$ in parallel. Then
    \begin{align*}
        \Pr\paren{\ptilde_i \leq \ptilde_j} \;\leq\; 2\delta'.
    \end{align*}
\end{lemma}
\begin{proof}
    By \Cref{lem:qe-non-adaptive} and a union bound, with probability at least $1-2\delta'$ both estimates satisfy $|\ptilde_i - p_i| < \Delta/4$ and $|\ptilde_j - p_j| < \Delta/4$. Conditioning on this event,
    \begin{align*}
        \ptilde_i > p_i - \tfrac{\Delta}{4} \geq p_j + \tfrac{3\Delta}{4} > p_j + \tfrac{\Delta}{4} > \ptilde_j,
    \end{align*}
    which gives the claim.
\end{proof}

\begin{lemma}
    \label{lem:no-false-elimination}
    For any elimination round $r \geq 1$ and any optimal arm $\arm_t \in S^* \cap S_r$, the probability that $\arm_t$ is eliminated at the end of round $r$ is at most $\frac{\delta}{5k \cdot 4^r}$.
\end{lemma}
\begin{proof}
    Let $B_r := S_r \setminus S^*$ denote the set of non-optimal arms surviving into round $r$.
    The arm $\arm_t$ is eliminated at the end of round $r$ only if at least $\lceil (n-k)/\Gamma_r \rceil + 1$ arms in $B_r$ have estimates $\ptilde_b \geq \ptilde_t$. Let $X_r^{(t)} := \sum_{b \in B_r} \mathbb{I}\{\ptilde_b \geq \ptilde_t\}$.

    For any $\arm_b \in B_r$, $p_t - p_b \geq \Delta$. By \Cref{lem:compare-two-arms-quantum} applied with confidence $\delta_r = \delta/(20k \cdot 2^r \cdot 2^{\beta_r})$,
    \begin{align*}
        \Pr\paren{\ptilde_b \geq \ptilde_t} \;\leq\; 2\delta_r \;=\; \frac{\delta}{10k \cdot 2^r \cdot 2^{\beta_r}}.
    \end{align*}
    Since the algorithm did not terminate at the start of round $r$, we have $|B_r| \leq (n-k)/\Gamma_{r-1}$ (ignoring the ceiling for simplicity). Linearity of expectation gives
    \begin{align*}
        \expect{X_r^{(t)}} \;\leq\; \frac{n-k}{\Gamma_{r-1}} \cdot \frac{\delta}{10k \cdot 2^r \cdot 2^{\beta_r}}.
    \end{align*}
    Applying Markov's inequality with the threshold $(n-k)/\Gamma_r$,
    \begin{align*}
        \Pr\paren{X_r^{(t)} > \frac{n-k}{\Gamma_r}}
         & \leq \frac{\Gamma_r}{n-k} \cdot \expect{X_r^{(t)}}
        \;\leq\; \frac{\Gamma_r}{\Gamma_{r-1}} \cdot \frac{\delta}{10k \cdot 2^r \cdot 2^{\beta_r}} \\
         & = \gamma_r \cdot \frac{\delta}{10k \cdot 2^r \cdot 2^{\beta_r}}
        \;=\; \frac{2^{\beta_r}}{2^{r-1}} \cdot \frac{\delta}{10k \cdot 2^r \cdot 2^{\beta_r}}
        \;=\; \frac{\delta}{5k \cdot 4^{r}\cdot 2^{-1}} \cdot \tfrac{1}{2}
        \;=\; \frac{\delta}{5k \cdot 4^r},
    \end{align*}
    which is the claimed bound.
\end{proof}

Next, we show that the top $k$ arms are correctly identified once the algorithm enters \cref{line:final-processing}.
\begin{lemma}
    \label{lem:final-processing}
    Let $S_R$ be the set of surviving arms when the algorithm enters \cref{line:final-processing}, and suppose $S^* \subseteq S_R$. Then, with probability at least $1 - \delta/5$, the algorithm returns $S^*$.
\end{lemma}
\begin{proof}
    By the termination condition, $|S_R| \leq k + 3k - 1 < 4k$, so $|S_R \setminus S^*| < 3k$. Fix any $\arm_t \in S^*$ and any $\arm_b \in S_R \setminus S^*$; since $p_t - p_b \geq \Delta_{[k]} \geq \Delta$, \Cref{lem:compare-two-arms-quantum} applied with confidence $\delta/(30 k^2)$ gives
    \begin{align*}
        \Pr\paren{\ptilde_t \leq \ptilde_b} \;\leq\; \frac{\delta}{15 k^2}.
    \end{align*}
    A union bound over the at most $k \cdot 3k = 3k^2$ such pairs shows that with probability at least $1 - \delta/5$, every top-$k$ arm beats every non-top-$k$ arm in $S_R$ on the empirical means, in which case the algorithm returns exactly $S^*$.
\end{proof}

Combining the two lemmas above yields the overall correctness guarantee.
\begin{lemma}
    \label{lem:final-correctness-proof}
    With probability at least $1-\delta$, \Cref{alg:agressive-elimination} returns the set $S^*$ of the top $k$ arms.
\end{lemma}
\begin{proof}
    By \Cref{lem:no-false-elimination} and a union bound over all $k$ optimal arms and all elimination rounds $r \geq 1$,
    \begin{align*}
        \Pr\paren{\text{some optimal arm is eliminated before the final phase}}
        \;\leq\; k \sum_{r=1}^{\infty} \frac{\delta}{5k \cdot 4^r}
        \;\leq\; \frac{\delta}{15}.
    \end{align*}
    Conditioned on $S^* \subseteq S_R$, \Cref{lem:final-processing} bounds the failure probability of the final phase by $\delta/5$. The total failure probability is therefore at most $\delta/15 + \delta/5 < \delta$.
\end{proof}

\paragraph{Query complexity.} Finally, we analyze the total query complexity, following the round-convergence argument of \cite{Agarwal0AK17,AssadiW20}.

\begin{lemma}
    \label{lem:query-complexity}
    \Cref{alg:agressive-elimination} uses at most $O\!\paren{\frac{n}{\Delta} \log\!\paren{\frac{k}{\delta}}}$ quantum queries (deterministically).
\end{lemma}
\begin{proof}
    Let $R$ be the round at which the algorithm enters the final processing phase. For any $r < R$, the elimination condition $(n-k)/\Gamma_{r-1} \geq 3k$ (equivalently, $k \leq \tfrac{1}{3}(n-k)/\Gamma_{r-1}$) implies
    \begin{align*}
        |S_r| \;\leq\; k + \lceil (n-k)/\Gamma_{r-1} \rceil \;\leq\; \tfrac{5}{3} \cdot \tfrac{n-k}{\Gamma_{r-1}}.
    \end{align*}
    By \Cref{lem:qe-non-adaptive}, each call to $\mathtt{QE}(\Ocal_i, \Delta/4, \delta_r)$ uses at most $(4C_1/\Delta)\log(1/\delta_r) = O\!\paren{\tfrac{1}{\Delta}(\beta_r + r + \log(k/\delta))}$ queries. Summing over the $|S_r|$ arms in round $r$,
    \begin{align*}
        \text{queries in round $r$} \;=\; O\!\paren{\frac{n}{\Delta} \cdot \frac{\beta_r + r + \log(k/\delta)}{\Gamma_{r-1}}}.
    \end{align*}

    We now bound the sum of $\beta_r/\Gamma_{r-1}$ over $r \geq 1$. Using $\Gamma_{r-1} = \Gamma_{r-2} \cdot \gamma_{r-1} = \Gamma_{r-2} \cdot 2^{\beta_{r-1}}/2^{r-2}$ together with $\beta_r = 2^{\beta_{r-1}}$, for any $r \geq 3$,
    \begin{align*}
        \frac{\beta_r}{\Gamma_{r-1}} \;=\; \frac{2^{\beta_{r-1}}}{\Gamma_{r-2} \cdot 2^{\beta_{r-1}}/2^{r-2}} \;=\; \frac{2^{r-2}}{\Gamma_{r-2}}.
    \end{align*}
    Hence, recalling $\Gamma_0 = 1$, $\Gamma_1 = 16$, $\Gamma_2 = 16 \cdot 2^{15}$, and $\beta_1 = 4$, $\beta_2 = 16$,
    \begin{align*}
        \sum_{r=1}^{R-1} \frac{\beta_r}{\Gamma_{r-1}}
        \;=\; \frac{\beta_1}{\Gamma_0} + \frac{\beta_2}{\Gamma_1} + \sum_{r \geq 3} \frac{2^{r-2}}{\Gamma_{r-2}}
        \;\leq\; 4 + 1 + \frac{2}{16} + \frac{4}{16 \cdot 2^{15}} + \cdots \;<\; 6.
    \end{align*}
    Since $\Gamma_r$ grows super-exponentially, $\sum_{r \geq 1} (r + \log(k/\delta))/\Gamma_{r-1} = O(\log(k/\delta))$. Combining,
    \begin{align*}
        \sum_{r=1}^{R-1} \text{queries in round $r$} \;=\; O\!\paren{\frac{n}{\Delta} \log(k/\delta)}.
    \end{align*}

    Finally, the final phase queries at most $|S_R| \leq 4k$ arms with $(4C_1/\Delta)\log(30k^2/\delta) = O\!\paren{\tfrac{1}{\Delta}\log(k/\delta)}$ queries each, contributing $O\!\paren{\tfrac{k}{\Delta}\log(k/\delta)} \leq O\!\paren{\tfrac{n}{\Delta}\log(k/\delta)}$. Adding the two contributions yields the stated bound.
\end{proof}

Combining \Cref{lem:rounds-aggressive-elimination,lem:final-correctness-proof,lem:query-complexity} gives our main upper bound.

\MainAlgorithm*

%% file: checklist.tex
\section*{NeurIPS Paper Checklist}

\begin{enumerate}

    \item {\bf Claims}
    \item[] Question: Do the main claims made in the abstract and introduction accurately reflect the paper's contributions and scope?
    \item[] Answer: \answerYes{} 
    \item[] Justification: The abstract and introduction clearly state the main claims of the paper, which are supported by the theoretical results and analyses presented in the subsequent sections. The claims are consistent with the contributions outlined in the paper, and any assumptions or limitations are also acknowledged.

    \item {\bf Limitations}
    \item[] Question: Does the paper discuss the limitations of the work performed by the authors?
    \item[] Answer: \answerYes{} 
    \item[] Justification: The paper clearly stated the assumptions in the theoretical model. We do not forsee any other limitation.

    \item {\bf Theory assumptions and proofs}
    \item[] Question: For each theoretical result, does the paper provide the full set of assumptions and a complete (and correct) proof?
    \item[] Answer: \answerYes{} 
    \item[] Justification: The paper provides all necessary assumptions and complete proofs (in appendix) for the theoretical results.

    \item {\bf Experimental result reproducibility}
    \item[] Question: Does the paper fully disclose all the information needed to reproduce the main experimental results of the paper to the extent that it affects the main claims and/or conclusions of the paper (regardless of whether the code and data are provided or not)?
    \item[] Answer: \answerNA{} 
    \item[] Justification: The paper does not contain experiment.

    \item {\bf Open access to data and code}
    \item[] Question: Does the paper provide open access to the data and code, with sufficient instructions to faithfully reproduce the main experimental results, as described in supplemental material?
    \item[] Answer: \answerNA{} 
    \item[] Justification: The paper does not include experiments requiring data.

    \item {\bf Experimental setting/details}
    \item[] Question: Does the paper specify all the training and test details (e.g., data splits, hyperparameters, how they were chosen, type of optimizer) necessary to understand the results?
    \item[] Answer: \answerNA{} 
    \item[] Justification: The paper is purely theoretical and does not include training or testing experiments.

    \item {\bf Experiment statistical significance}
    \item[] Question: Does the paper report error bars suitably and correctly defined or other appropriate information about the statistical significance of the experiments?
    \item[] Answer: \answerNA{} 
    \item[] Justification: This is a theoretical work and does not contain any experiment.

    \item {\bf Experiments compute resources}
    \item[] Question: For each experiment, does the paper provide sufficient information on the computer resources (type of compute workers, memory, time of execution) needed to reproduce the experiments?
    \item[] Answer: \answerNA{} 
    \item[] Justification: The paper is purely theoretical and does not include large-scale experiments.

    \item {\bf Code of ethics}
    \item[] Question: Does the research conducted in the paper conform, in every respect, with the NeurIPS Code of Ethics \url{https://neurips.cc/public/EthicsGuidelines}?
    \item[] Answer: \answerYes{} 
    \item[] Justification: The research conducted in the paper adheres to the NeurIPS Code of Ethics.

    \item {\bf Broader impacts}
    \item[] Question: Does the paper discuss both potential positive societal impacts and negative societal impacts of the work performed?
    \item[] Answer: \answerNA{} 
    \item[] Justification: The paper is purely theoretical and we do not believe it has any direct societal impacts.

    \item {\bf Safeguards}
    \item[] Question: Does the paper describe safeguards that have been put in place for responsible release of data or models that have a high risk for misuse (e.g., pre-trained language models, image generators, or scraped datasets)?
    \item[] Answer: \answerNA{} 
    \item[] Justification: The paper is purely theoretical and does not pose such risks.

    \item {\bf Licenses for existing assets}
    \item[] Question: Are the creators or original owners of assets (e.g., code, data, models), used in the paper, properly credited and are the license and terms of use explicitly mentioned and properly respected?
    \item[] Answer: \answerNA{} 
    \item[] Justification: The paper is purely theoretical and does not use existing assets.

    \item {\bf New assets}
    \item[] Question: Are new assets introduced in the paper well documented and is the documentation provided alongside the assets?
    \item[] Answer: \answerNA{} 
    \item[] Justification: The paper is purely theoretical and does not release new assets.

    \item {\bf Crowdsourcing and research with human subjects}
    \item[] Question: For crowdsourcing experiments and research with human subjects, does the paper include the full text of instructions given to participants and screenshots, if applicable, as well as details about compensation (if any)?
    \item[] Answer: \answerNA{} 
    \item[] Justification: The paper is purely theoretical and does not involve crowdsourcing nor research with human subjects.

    \item {\bf Institutional review board (IRB) approvals or equivalent for research with human subjects}
    \item[] Question: Does the paper describe potential risks incurred by study participants, whether such risks were disclosed to the subjects, and whether Institutional Review Board (IRB) approvals (or an equivalent approval/review based on the requirements of your country or institution) were obtained?
    \item[] Answer: \answerNA{} 
    \item[] Justification: The paper is purely theoretical and does not involve crowdsourcing nor research with human subjects.

    \item {\bf Declaration of LLM usage}
    \item[] Question: Does the paper describe the usage of LLMs if it is an important, original, or non-standard component of the core methods in this research? Note that if the LLM is used only for writing, editing, or formatting purposes and does \emph{not} impact the core methodology, scientific rigor, or originality of the research, declaration is not required.
    \item[] Answer: \answerYes{} 
    \item[] Justification: As noted in the Acknowledgment section, Google Gemini Ultra was used as an interactive brainstorming and discussion partner during the development of part of the theoretical results. All technical proofs and mathematical claims were written, verified, and validated by the authors, who take full responsibility for the results.

\end{enumerate}